\documentclass[10pt,twocolumn,letterpaper]{article}

\usepackage{wacv}              

\newcommand{\AG}[1]{\textbf{\color{red}[AG: #1]}}

\newcommand{\dataset}[0]{Q-Count}
\newcommand{\approach}[0]{ETCounts}

\usepackage{graphicx}
\usepackage{booktabs}
\usepackage{wrapfig}
\usepackage{tablefootnote}
\usepackage{tabularray}
\usepackage{multirow}
\usepackage{graphicx}
\usepackage{cuted}
\usepackage{listings}

\usepackage{cuted}
\usepackage{afterpage}
\usepackage[accsupp]{axessibility}  

\definecolor{wacvblue}{rgb}{0.21,0.49,0.74}
\usepackage[pagebackref,breaklinks,colorlinks,allcolors=wacvblue]{hyperref}

\def\wacvPaperID{1023} 
\def\confName{WACV}
\def\confYear{2027}

\title{Every Token Counts: A Self-Similarity based Framework for Counting in Video-LLMs}

\author{
  Ayush Gupta$^{1,2,3}$\thanks{Work done as an intern at Amazon.} \quad
  Yan Li$^{3}$ \quad
  Srinivas Parthasarthy$^{3}$ \quad
  Jim Thomas$^{3}$ \\[0.5em]
  $^{1}$Capital One \quad $^{2}$Johns Hopkins University \quad $^{3}$Amazon \\
  {\tt\small ayush.gupta3@capitalone.com, yanliai@amazon.nl, \{parsrini, jimthoma\}@amazon.com}
}

\begin{document}

\maketitle
\thispagestyle{empty} 

\vspace{-10cm}

\begin{strip}
    \centering
    \includegraphics[width=\linewidth]{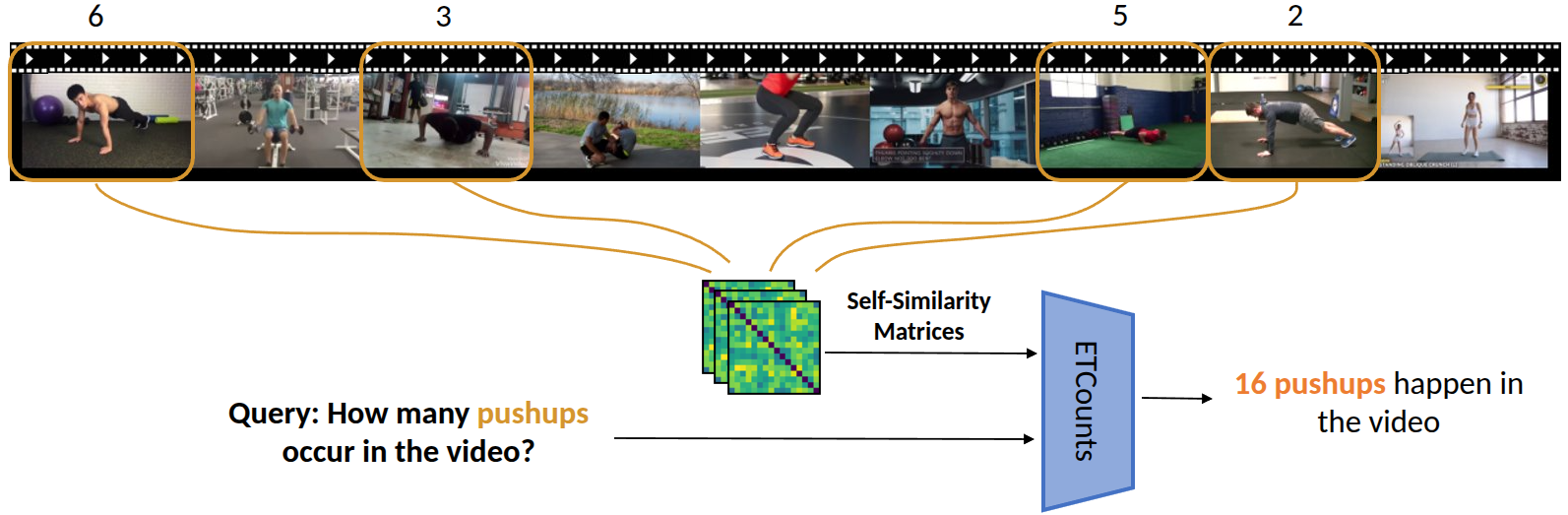}
    \vspace{-3mm}
    \captionof{figure}{We present \approach, an approach for improving the counting abilities of Video-LLMs. Given a potentially hour long video and a counting query which may be relevant to only part of the video, our method uses self-similarity to generate correct counts while also preserving general video understanding capabilities of Video-LLMs.}
    \label{fig:teaser}
    \vspace{-2mm} 
\end{strip}

\vspace{-2mm}
\begin{abstract}
\vspace{-7mm}

Video-LLMs have emerged as powerful tools 
for video understanding, but they still struggle with fine-grained tasks like counting.
Simple fine-tuning on counting data 
improves this, however it comes at a cost of 
general video understanding performance.
To address this, we propose \approach, a method which leverages self-similarity to capture local fine-grained counting information. 
We inject this into the model 
using a dynamic residual correction framework to preserve general video reasoning performance.
We evaluate this approach on our curated counting dataset \dataset, featuring longer videos and multiple actions per video as opposed to current single-action repetitive counting datasets.
Experiments on \dataset, Video-MME and MVBench show that our approach reduces counting error by up to \textbf{60\%} 
while maintaining effectiveness on other tasks.

%


\end{abstract}

\section{Introduction}
\label{sec:intro}

Video Large Language Models (Video-LLMs) have emerged as powerful and versatile tools for video understanding. Their ability to process and interpret visual information with natural language allows them to perform a wide array of tasks.
Among the fundamental skills required for comprehensive video understanding, counting is of critical importance. The ability to count objects or action repetitions serves not only as a standalone task but also as an essential sub-component for higher-level reasoning. For instance, consider a scene at a dinner table. To answer the question, "\texttt{Are enough plates set out for everyone?}", a model must first count the number of people and the number of plates, and then reason about these two quantities to arrive at a conclusion.

For the specific task of counting, highly performant regression-based models~\cite{transrac, ovr, pedestrian-count, ped-count2} exist. However, these models are typically designed for specialized counting tasks, such as repetitive action counting (RAC)~\cite{repnet, transrac} or pedestrian counting~\cite{pedestrian-count, ped-count2} which can not work in diverse scenarios. 
Some methods are designed to handle open-world videos~\cite{grad_curl_repeat, siandso, live_repetition}, but they mostly work on short clips of a few seconds and also lack the capacity for general video reasoning.
They can provide a numeric answer, but they cannot use that number to answer complex, multi-step questions, like the dinner table example. 
While Video-LLMs offer a potential alternative with their reasoning abilities, detailed analysis shown in \cref{tab:task-wise-videomme} reveals they still perform poorly on counting tasks.
Thus, there is a need to improve Video-LLMs' counting abilities.

Simple finetuning of Video-LLMs on the aforementioned counting datasets like~\cite{transrac} improves counting performance as shown in~\cref{sec:dataset}. However, this leads to a drop in their general video reasoning abilities. 
For example, on a general VQA benchmark like Video-MME~\cite{videomme}, the performance drops from 62.7\% to 54.2\% after this counting-specific finetuning.
This is the classic forgetting problem~\cite{forgetting1, forgetting2}. 
Thus, it is important to improve counting while maintaining general video understanding capabilities.

To process long videos, many Video-LLMs employ some form of token merging/reduction to compress visual information into fewer tokens. 
While this works well in preserving the overall semantics of the video, we show that this may reduce the model's effectiveness on fine-grained tasks like counting.
For example, for some shorter videos, simply reducing token merging can improve counting performance from 22\% to 31\% without any retraining (see \cref{sec:ablations}).
However, removing token reduction completely is not practical for longer videos due to context length limitations of the LLM.
Thus, a token-merging method that can prevent this information loss is needed. 

To address these issues, we develop a self-similarity based framework to preserve the fine-grained information lost in token reduction. 
To ensure that general reasoning abilities are not compromised, we introduce a dynamic residual correction mechanism to safely inject self-similarity information into the model.
We train and evaluate our models on the challenging task of query-based counting on new and existing benchmarks to demonstrate that this approach works with multiple Video-LLM frameworks.
To summarize, our primary contributions are as follows:

\begin{itemize}
    \item Identifying token reduction as a potential bottleneck, we develop a \textbf{self-similarity based framework} to improve counting in Video LLMs.

    \item We introduce a \textbf{dynamic residual correction }mechanism to inject counting information without disrupting general video reasoning abilities of the model.

    
    \item To validate the method, we evaluate on a new \textbf{`query-based'} counting task on a newly curated dataset~\dataset, which we plan to make publicly available, along with extensive evaluations on general benchmarks like Video-MME and MVBench.
\end{itemize}

\section{Background and Related Work}
\label{sec:rel-works}


\textbf{Video LLMs.}
These are a class of multimodal models~\cite{multimodal1, multimodal2, videollama2} that can process videos and text. 
Video-LLMs typically consist of a vision encoder, a connector, and a language decoder. 
The vision encoder is usually a CLIP encoder~\cite{clip}, and the decoder is typically an LLM~\cite{internlm2, llama, multimodal2}. 
The connector is a small module which maps visual tokens to the text domain.
Inheriting from the strong reasoning abilities of LLMs~\cite{reasoning-llm1, reasoning-llm2}, Video-LLMs are also able to reason about the contents of the video.
However, they still struggle with fine-grained tasks like counting.

\textbf{Token Reduction.}
To process longer videos, Video-LLMs typically utilize some form of token merging or reduction~\cite{internvideo, videochatflash, chatunivi, videollama, countllm} to handle compute and context length limitations of the LLM.
There is a large diversity in the specific techniques used to achieve this; ~\cite{chatunivi} uses a DPC-KNN based approach, while \cite{internvideo} uses spatio-temporal similarity based merging. \cite{videollama} uses a Q-Former to aggregate tokens, while \cite{countllm} uses a periodicity transformer to achieve the same task. \cite{videochatflash} uses a hierarchical compression (HiCo) technique based on nearest neighbors to reduce the number of tokens.
However, all of these different techniques have the same goal - to reduce the number of visual tokens. This preserves the general understanding of the video content, but can potentially lead to a loss of fine-grained information necessary for counting. 




\textbf{Video counting.}
The counting problem in videos has been explored in different contexts, such as crowd counting~\cite{pedestrian-count, ped-count2, ped-count3}, vehicle counting~\cite{vehicle-count1, vehicle-count2}, and Repetitive Action Counting (RAC)~\cite{transrac, ovr, repnet, ESCounts}.
Most of these tasks refer to counting special types of objects (vehicles or pedestrians) in the scene. 
RAC aims to count general actions over time, but current datasets only focus on counting repetitions of a single action in a short clip~\cite{repnet, transrac, ovr, grad_curl_repeat}.
For the RAC task, regression based models are able to perform very well~\cite{repnet_clarification, ESCounts, transrac}. 
Video-LLMs have also been specialized for the single-action counting task~\cite{countllm}.
However, most of these works focus on developing a counting specific solution, rather than improve the counting abilities of reasoning models like Video-LLMs.


\begin{figure*}
    \centering
    \includegraphics[width=0.8\linewidth]{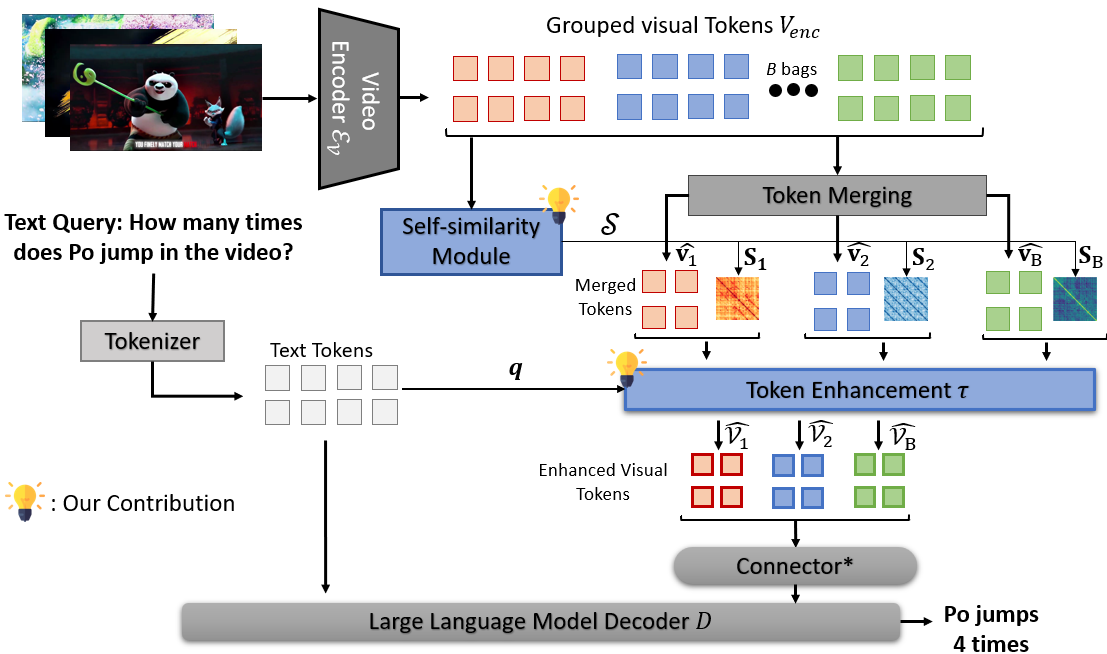}
    \caption{Overview of our method. 
    Regular token merging/reduction reduces the number of tokens, but loses fine-grained information. Thus, we compute self-similarity matrices (SSMs) before token reduction, and re-inject this into the tokens through $\tau$. This makes the tokens aware of counting relevant repetition information, improving performance.\protect\footnotemark}
    \label{fig:framework}
    \vspace{-3mm}
\end{figure*}

We propose \approach, a framework for improving the counting abilities of Video-LLMs by capturing the information lost during token reduction.
We aim to improve the counting performance of these models on complex videos with multiple actions, without disrupting their general video reasoning abilities.


\section{Methodology}
\label{sec:method}



\textbf{Overview.}
Given a video $\mathbf{V}$ and a text query $q$, our task is to generate a natural language response to $q$.
Token-reduction may lead to information loss, which can affect performance on fine-grained tasks like counting.
To address this, \approach~first computes self-similarity matrices (SSMs) from the entire set of tokens before reduction, through a Self-Similarity Module.
After token reduction, a Token Enhancement Module $\tau$ re-integrates the SSM information back into the tokens to yield enhanced tokens $\mathcal{\hat{V}}$.
$\tau$, conditioned on $q$, allows the model to selectively incorporate SSM features based on $q$. 
Finally, $\mathcal{\hat{V}}$ and $q$ are fed into a language decoder $\mathcal{D}$. 
An overview is shown in \cref{fig:framework}. We describe the method in detail below.

\footnotetext{Note that in some Video-LLMs, token reduction happens within the connector (e.g. Q-Former in~\cite{videollama}, periodicity transformer in~\cite{countllm}. So the connector* module is optional in the figure.}

\subsection{Video Encoder and Token Reduction/Merging}
\label{sec:video-enc-and-merging}
Given an input video $\mathbf{V}$ with $N$ frames,
the video encoder $\mathcal{E_V}$ samples a subset of $n$ frames and computes a set of visual tokens.
Generally, $\mathcal{E_V}$ is a CLIP-like encoder~\cite{clip}.
The visual tokens are grouped into $B$ bags, each with $T$ tokens 
\footnote{For simplicity, this description assumes the same number of tokens $T$ in each bag, however, some models may have a distinct $T_b$ for each bag $b$.}.
We denote the grouped tokens as $\mathbf{V}_\text{enc} = \{\mathbf{v}_1, \mathbf{v}_2, \dots, \mathbf{v}_B\}$, where each $\mathbf{v}_b \in \mathbb{R}^{T \times d_t}$ represents the $T$ tokens in the $b^{th}$ bag, and $d_t$ is the token dimension.
The $T$ tokens within each bag $\mathbf{v}_b$ are merged into a smaller set of $t$ tokens, denoted by 
$\mathbf{\hat{v}}_b \in \mathbb{R}^{t \times d_t}$
through a token reduction operation.


As discussed in \cref{sec:rel-works}, a lot of different techniques exist for token reduction, with the common goal of reducing the redundancy in the visual tokens. 
We observe that all these approaches have an implicit grouping of some kind, and we name these groups as `bags' for convenience of explanation. 
Thus, even though different token reduction methods differ into how they create the groups and how they actually reduce the number of tokens, the `grouping into bags' framework described above is a general abstraction over all these techniques.
For example, in~\cite{videochatflash}, the k-nearest neighbor clusters in the token hierarchy which are going to be compressed together represent the tokens in the same `bag'. 
In~\cite{countllm}, all the tokens attended to by the periodicity transformer while generating a particular periodicity query represent tokens in the same `bag'.
More backbone-specific details are included in Appendix \cref{sec:backbone-specific-details}.
For the sake of brevity, and to abstract model-specific details, we shall use the term `token merging' to denote all these token reduction methods going forward.

\subsection{Self-Similarity Matrix Computation}
\label{sec:ssm-computation}

Self Similarity Matrices (SSMs) have been a popular tool for video understanding and video counting~\cite{ssm1, ssm2, repnet}.
The idea is that repetitions of a particular action look visually similar, which can be captured in an SSM generated from frame-level visual features.
We introduce this concept to Video-LLMs, to capture \emph{token-level} similarities and prevent information loss from token merging.

Recall from \cref{sec:video-enc-and-merging} that tokens within each bag $\mathbf{v}_b$ are merged to reduce the bag size from $T$ to $t$ tokens.
Crucially, \textit{before} this merging operation is done, we compute an SSM $\mathbf{S}_b \in \mathbb{R}^{T \times T}$ for each bag of $T$ tokens. 
Specifically, for each bag $\mathbf{v}_b = \{\mathbf{v}_{b,1}, \mathbf{v}_{b,2}, \dots, \mathbf{v}_{b,T}\}$, we compute an SSM $\mathbf{S}_b$ where each element $\mathbf{S}_b[i,j]$ represents the cosine similarity between the $i^{th}$ and $j^{th}$ tokens of the $b^{th}$ bag:

\begin{equation}
\mathbf{S}_b[i,j] = \frac{\mathbf{v}_{b,i} \cdot \mathbf{v}_{b,j}}{\|\mathbf{v}_{b,i}\| \|\mathbf{v}_{b,j}\|}
\end{equation}

where ($\cdot$) represents the vector dot product. Doing this for all the $B$ bags of tokens yields a sequence of $B$ SSMs, denoted by $\mathcal{S} = \{\mathbf{S}_1, \mathbf{S}_2, \dots, \mathbf{S}_B\}$. 
Since each $\mathbf{S}_b$ is computed before the token merging operation, it captures the self-similarity structure of the visual tokens within the local spatio-temporal context of each bag \textit{before} merging. 

We think that this self-similarity structure contains useful repetition information. 
Specifically, $\mathcal{S}$ captures which tokens were similar to each other \emph{before} they were merged together. 
Intuitively, through the SSMs, the model can become aware about the similarity distribution of the tokens in the pre-merged state and thus infer the positions of similar tokens.
We think that this extra information, which would have otherwise been lost, helps the model in counting. 

While this method and the use of SSMs has been inspired by previous work~\cite{repnet, repnet_clarification}, recall that our formulation computes token-level self-similarity as opposed to frame-level self-similarity. 
The specific spatio-temporal location each token corresponds to depends upon the architecture of $\mathcal{E_V}$, but in general, each token represents only part of a frame. 
Thus, one SSM may not give a full picture of the video as in previous works~\cite{repnet}. Thus, we construct the full structure $\mathcal{S}$ and use it to re-inject count information back into the tokens, which we describe next.



\subsection{Token Enhancement}


The primary goal of the token enhancement module $\tau$ is to selectively incorporate the fine-grained temporal information captured by $\mathcal{S}$
back into the merged visual tokens $\mathbf{\hat{v}_b}$, to generate enhanced tokens $\mathcal{\hat{V}}_b$.
This re-insertion of information needs to be done in a way which boosts counting performance \emph{without} compromising other video understanding tasks. 
To achieve this, we propose residual token enhancement with dynamic weighting.

\begin{figure} 
    \vspace{-3mm}
    \centering
    \includegraphics[width=0.40\textwidth]{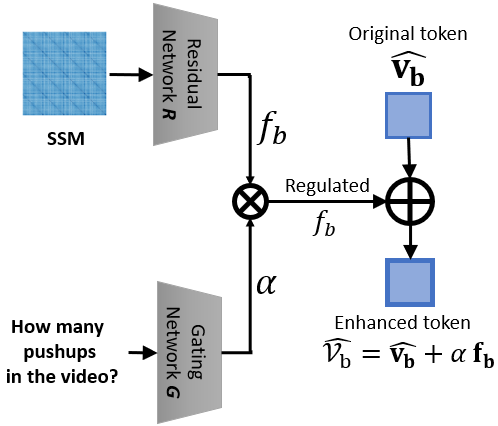}
    \caption{The residual integration framework. The SSM is compressed into a feature $f_b$, which is scaled by a dynamic weight $\alpha$ computed from the query. This information is added to the token $\mathbf{\hat{v}}$ to improve counting without disrupting the general performance. 
    }
    \vspace{-3mm}
    \label{fig:residual-integration}
\end{figure}

\textbf{Residual token enhancement.}
Inspired by previous works on domain adaptation~\cite{rg-gait, residual_correction2, resnet}, we use the idea of residual correction to enhance the tokens. 
We use a residual network $R$ to map the $b^{th}$ SSM $\mathbf{S}_b$ to a residual feature $\mathbf{f}_b$:

\begin{align}
\mathbf{f}_{b} &= R(\mathbf{S}_b) 
\end{align}

where $\mathbf{f}_{b} \in \mathbb{R}^{d_t}$ is the same shape as the tokens $\mathbf{\hat{v}}_b$. 
$R$ consists of a pooling layer, followed by two feed-forward layers with a hidden dimension $d_b$. 
$\mathbf{f}_{b}$ contains counting-relevant information from the SSM, used to enhance the visual tokens $\mathbf{\hat{v}_b}$ through residual addition: 

\begin{equation}
\hat{\mathcal{V}_b} = \mathbf{\hat{v}_b} + \alpha \, \mathbf{f}_b
\label{eqn:residual-add}
\end{equation}

Here, $\hat{\mathcal{V}_b} \in \mathbb{R}^{t \times d_t}$ are the enhanced visual tokens, and $\alpha \in \mathbb{R}$ is a weighting factor for residual correction~\cite{rg-gait}.
Note that this operation is applied to tokens of each bag $b$ independently.
This allows the model to incorporate the SSM information into visual tokens to improve counting.

\textbf{Dynamic Weighting.}
In \cref{eqn:residual-add}, $\alpha$ controls the amount of SSM information flowing into $\hat{\mathcal{V}}_b$.
Instead of keeping it fixed, we dynamically vary $\alpha$ conditioned on the query.
The idea is that counting-relevant queries need more SSM information in the tokens, but this extra information might be distracting for general video understanding. 
For this, we employ a gating network $G$ that uses the tokenized text query $q$ to dynamically compute $\alpha$, as:

\begin{equation}
    \alpha = sigmoid(G(m(q)))
\end{equation}

where $G$ is a two-layer MLP, and $m$ represents a mean-pool operation on the query tokens $q$.
A sigmoid function is used to ensure $\alpha \in \{0, 1\}$.
We observe that keeping $G$ a two layer MLP is sufficient enough to estimate a soft `counting intent' within $q$.
This dynamic weighting approach allows the model to selectively include the SSM information only when it is beneficial.
The method is shown in \cref{fig:residual-integration}.

\subsection{Connector, LLM and Training}

Finally, the SSM-enhanced tokens $\{\mathcal{\hat{V}}_b | b \in \{1, B\}\}$ are passed through the remaining components of the Video-LLM as usual; namely the connector\footnote{If an additional connector exists - see note on \cref{fig:framework}} and the LLM. 
We do not make any assumptions about the architecture of these components, and demonstrate our method's effectiveness with multiple backbone Video-LLM architectures. 
Unless specified otherwise, we perform full finetuning of the Video-LLM and the additionally introduced $R$ and $G$ networks. We try to keep all training settings the same as the original implementation of the backbone Video-LLMs.
More model-specific details are given in the appendix. 


\subsection{Implementation Details}
We try our approach with different Video-LLM architectures~\cite{internvideo, videochatflash, countllm}. 
Unless otherwise specified, we train the original Video-LLM with the settings provided in the official implementations.
For example, for InterVideo2.5, the initial learning rate is 2e-6 for the vision encoder, and 1e-5 for the LLM and the connector. 
Token Dropout is enabled, and temporal merging span is set to 4 for InternVideo2.5.
The $R$ and $G$ networks are trained with different initial learning rates, determined by grid search to be 5e-5.
We use the cosine learning rate scheduler with a warmup ratio of 0.03.
We downsample the SSMs using maxpooling to preserve the maximum similarity values, and flatten them before passing them to the residual network $R$.
We sample a fixed number of frames $n$ = 128 from the video for consistency across models.
We train and evaluate our models on 8x NVIDIA A100 40GB GPUs.
More implementation details for other models are provided in the appendix.

\section{\dataset~Dataset}
\label{sec:dataset}


\textbf{Why create a new dataset?}
Existing pretraining datasets for Video-LLMs usually do not contain a dedicated category for counting tasks.
Specialized counting datasets exist, like repetitive action counting (RAC)~\cite{ovr, transrac, ucfrep, repnet, grad_curl_repeat}. 
However, these are limited in scope - typically consisting of short video clips (10-20s) focused on a single repetitive activity such as \texttt{pushups} or \texttt{jumping jacks}.
We observed that training Video-LLMs on RAC datasets is usually  insufficient for general video understanding. 
We finetuned InternVideo2.5~\cite{internvideo} on RepCount~\cite{transrac}. 
This improved the Mean Absolute Error (MAE) on RepCount from 1.03 to 0.51, the performance on the more general Video-MME benchmark dropped from 62.7\% to 54.2\%. 

We hypothesize that the short and highly specialized nature of the videos in RAC datasets like RepCount may be one of the factors responsible for this drop.
These datasets contain short clips of a single action, whereas natural videos like those in Video-MME are longer (upto an hour) and contain a diverse set of events.
To this end, we create a new video counting dataset called \dataset, where we combine multiple short clips taken from RAC datasets. 
In \cref{sec:ablations}, we show that training on \dataset~can help prevent the performance drop on general video queries to some extent.
First, we describe the dataset below.



\begin{figure*}[t]
    \centering
    \includegraphics[width=0.98\linewidth]{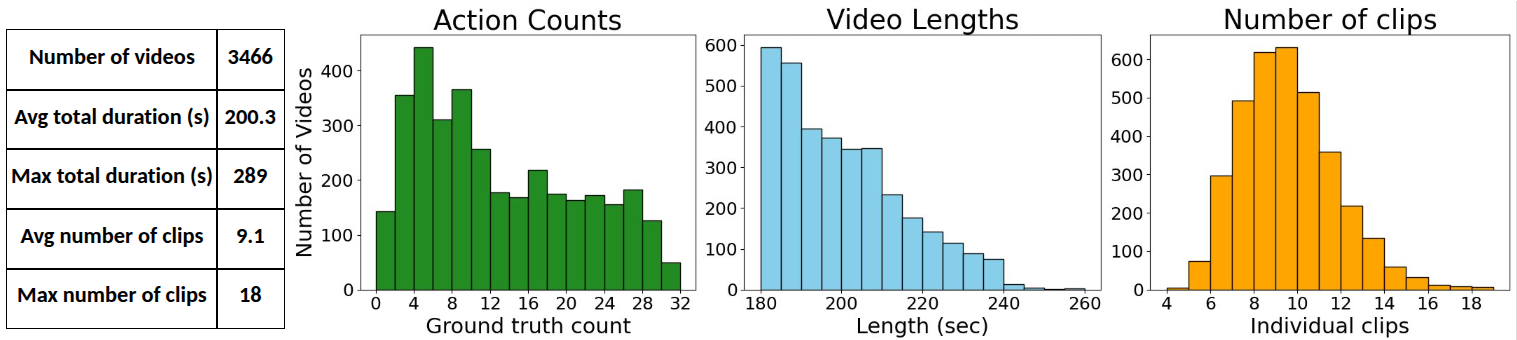}
    \caption{Some statistics about the videos in \dataset. Total duration refers to the whole combined video, and clips refer to the individual constituent clips used to construct the full video.
    The histograms show the distribution of the total action repetitions, video lengths and the number of clips for different videos. 
    We can see that most videos are constructed by combining 8-12 constituent clips, resulting in videos where the action of interest is repeated from 0 to 32 times.
    }
    \label{fig:data_stats_only}
    \vspace{-4mm}
\end{figure*}

\begin{figure*}[t]
    \centering
    \includegraphics[width=\linewidth]{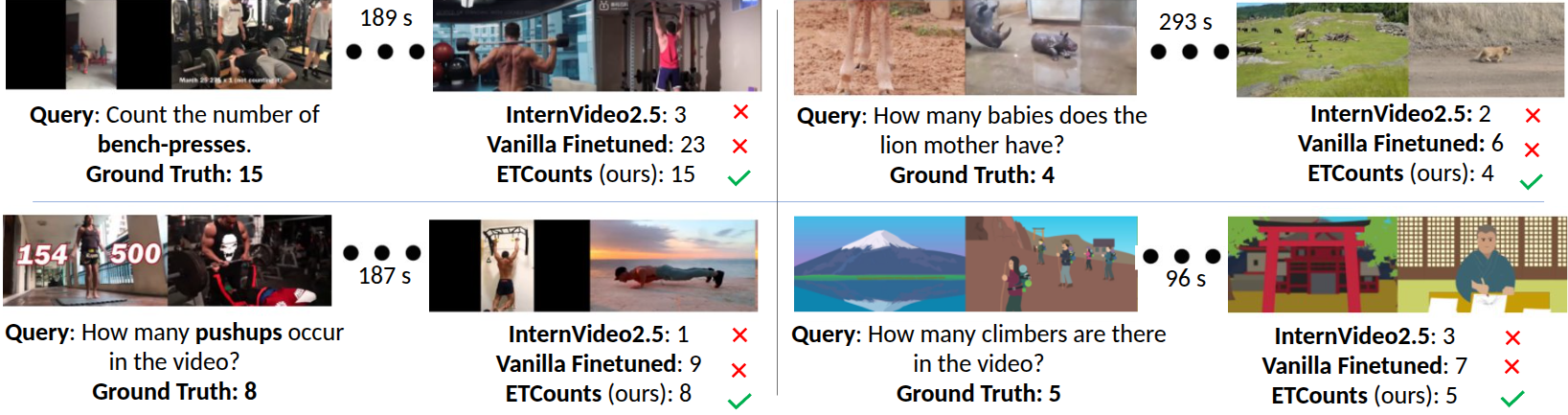}
    \vspace{-6mm}
    \caption{Qualitative examples showing counting performance. Examples from \dataset~and Video-MME are shown on the left and right respectively. Note that the counting queries refer to only small sections of the video and not the entire content.
    }
    \label{fig:qualitative-examples}
    \vspace{-1mm}
\end{figure*}

\textbf{Construction and Task description.}
\dataset~stands for Query-based counting.
It features videos with a diverse variety of actions created by stitching together multiple small video clips.
Specifically, long videos are constructed by joining together clips from the RepCount~\cite{transrac} dataset. Examples are shown in \cref{fig:teaser} and \cref{fig:qualitative-examples}.

To construct a video in \dataset, we randomly choose an `action of interest' from the action classes in RepCount, and sample some videos of this class. Next, we sample a set of `distractor' videos belonging to other action classes.
All the sampled video clips are shuffled and merged into a single long video, where each individual clip is shown one after the other.
The task setup is to count the repetitions of the action of interest while ignoring the distractors.

For example, a video may contain multiple instances of a person doing pushups, jumping jacks and pullups.
But the query would be to count just the number of pushups in the video--we call this \textit{query-based counting}. 
Counting among these distractors is more challenging than traditional RAC, as the model must first recognize the action, match it with the query, and decide whether to count the repetitions.
Since the same action can appear multiple times in a video, the model must count all instances and add them up to get the final answer, adding a further layer of complexity.

\textbf{Statistics.} In total, the dataset contains 3466 videos with an average length of 200 seconds, going up to almost 300 seconds (5 minutes).
The test set of \dataset, similarly built from the test set of RepCount without any overlap with the training set, consists of 404 videos with the same average length of 200 seconds. Each video in the test set consists of 8.8 different actions on average. Some statistics about the dataset are given in~\cref{fig:data_stats_only}.
Additional details about the dataset are included in the appendix.


\textbf{Discussion.}
Note that on the surface, videos in \dataset~look similar to clips from RepCount - since the source of the content is the same. 
But the complexity of the videos in \dataset~is greatly increased due to the presence of multiple actions done by multiple actors, and also by the drastic increase in the length of the videos from a few seconds to almost upto 5 minutes. 
Additionally, \dataset~introduces the more challenging task of \textit{query-based} counting, where a model must count only specific events in the video.
This is different from RAC datasets like RepCount, where the task is to count all the repetitions of the only activity happening in the clip.
We think that the query-based counting task is more suitable for  evaluating a Video-LLM's counting ability; hence, we use \dataset~to evaluate our models.
For completeness, we also provide results on the original RepCount in the appendix.

~\dataset~is similar in structure to the dataset used in \cite{multi-repcount}. However, \cite{multi-repcount} describes a different task setup, providing an exemplary video in the query. Our task setup does not assume this availability, with the queried action specified only in text.
Moreover, we are unable to use the dataset from~\cite{multi-repcount} since it has not been released yet.

\section{Analysis and Experiments}
\label{sec:experiments}

\begin{table*}[t]
\centering
\resizebox{\linewidth}{!}{%
\begin{tabular}{c|c|cccc|cccc|cc}
\multirow{2}{*}{\textbf{Backbone Model}}           & \textbf{Eval Dataset}   & \multicolumn{4}{c|}{\textbf{\dataset}}                         & \multicolumn{4}{c|}{\textbf{Video-MME Count}}                 & \multicolumn{2}{c}{\textbf{Video-MME General}}  \\ 
\cline{2-12}
                                          & \textbf{Metrics $\downarrow$} & \textbf{MAE}  & \textbf{OBOE} & \textbf{OBZE} & \textbf{RMSE} & \textbf{MAE}  & \textbf{OBOE} & \textbf{OBZE} & \textbf{RMSE} & \textbf{Accuracy $\uparrow$} & \textbf{$\Delta$ $\uparrow$}    \\ 
\hline
\multirow{3}{*}{\textbf{InternVideo2.5~\cite{internvideo}}}  & Original Model          & 1.05          & 0.86          & 0.95          & 15.67         & 0.42          & 0.37          & \textbf{0.66} & 6.5           & 62.7                   & -                      \\
                                          & Vanilla Finetuning      & 0.51          & 0.74          & 0.9           & \textbf{7.16} & 0.4           & 0.41          & 0.75          & 5.84          & 60.7                   & -2.0                   \\
                                          & \textbf{\approach (ours)}           & \textbf{0.41} & \textbf{0.66} & \textbf{0.88} & 7.24          & \textbf{0.33} & \textbf{0.35} & 0.67          & \textbf{5.35} & \textbf{63.2}          & \textbf{+0.5}           \\ 
\hline
\multirow{3}{*}{\textbf{VideoChat-Flash~\cite{videochatflash}}} & Original Model          & 0.83          & 0.85          & 0.95          & 12.29         & 0.6           & 0.5           & 0.79          & \textbf{6.43} & \textbf{63.5}          & -                      \\
                                          & Vanilla Finetuning      & 0.61          & 0.76          & 0.93          & 6.18          & 0.53          & 0.46          & 0.81          & 7.12          & 57.8                   & -5.7                   \\
                                          & \textbf{\approach (ours)}           & \textbf{0.42} & \textbf{0.71} & \textbf{0.92} & \textbf{5.92} & \textbf{0.46} & \textbf{0.44} & \textbf{0.74} & 7.59          & 63.3                   & \textbf{-0.2}          \\ 
\hline
\multirow{3}{*}{\textbf{CountLLM~\cite{countllm}}}        & Original Model          & -             & -             & -             & -             & -             & -             & -             & -             & -                      & -                      \\
                                          & Vanilla Finetuning      & 0.49          & 0.76          & 0.96          & 7.89          & 0.43          & 0.38          & \textbf{0.68} & 6.1           & -                      & -                      \\
                                          & \textbf{\approach (ours)}           & \textbf{0.43} & \textbf{0.68} & \textbf{0.9}  & \textbf{7.58} & \textbf{0.39} & \textbf{0.35} & \textbf{0.68} & \textbf{5.74} & -                      & -                     
\end{tabular}
}
\caption{\label{tab:main}
Our main results on the counting task using different Video-LLMs and different baselines. 
Best results for each model are shown in bold. Our SSM approach can enhance counting performance across different backbones.
Refer to \cref{sec:experimental-setup} for details on the metrics.
}
\vspace{-3mm}
\end{table*}

\subsection{Experimental Setup}
\label{sec:experimental-setup}

\textbf{Other Benchmarks.} 
In addition to \dataset, we evaluate our approach on the Video-MME and MVBench benchmarks.  
Firstly, for detailed analysis on the counting task, we create a new evaluation subset called \textbf{Video-MME Count}, by taking the counting queries from Video-MME and removing the answer choices. 
This forces the model to count naturally, rather than choose the closest option. Evaluating without giving answer choices also enables the use of counting-specific error metrics (like MAE) instead of accuracy.
Note that Video-MME contains multi-step counting questions, which involve counting as well as reasoning.
Beyond counting, we also evaluate on the full \textbf{Video-MME}~\cite{videomme} (900 videos, 2,700 queries) and \textbf{MVBench}~\cite{mvbench} (4,000 queries, 20 tasks) benchmarks to validate the performance on general video understanding tasks.


\textbf{Baselines and models.}
We experiment with three Video-LLMs: InternVideo2.5~\cite{internvideo}, VideoChat-Flash~\cite{videochatflash}, and a re-implementation of Count-LLM~\cite{countllm}. 
For each model, we compare the SSM-enhanced version against: (1) the \textbf{Original Model} (zero-shot evaluation) and (2) \textbf{Vanilla Finetuning} (the model finetuned on Q-Count).
Apart from SSM-related changes described in \cref{sec:method}, we keep all other finetuning and inference settings same as the original models' public implementations.
We have to re-implement Count-LLM to adapt it to the task of query-based counting on longer videos.
We follow all the settings described in the paper~\cite{countllm} (with changes described in the appendix).
Note that the zero-shot baseline is not applicable to Count-LLM, as it requires task-specific training.

\textbf{Metrics.}
We evaluate counting performance using four metrics: Mean Absolute Error (MAE), Off-by-One Error (OBOE), Off-by-Zero Error (OBZE), and Root Mean Squared Error (RMSE). 
Consistent with other RAC approaches~\cite{repnet_clarification, transrac}, we normalize MAE by the ground truth count. However, RMSE is not normalized. Thus, the counting metrics each give a different perspective on correctness, and are not to be compared with each other. 
For evaluating multiple-choice QA tasks, we use accuracy. 
To measure the drop in general VideoQA performance after counting-specific finetuning, we explicitly compute $\Delta$, which is the change in accuracy on Video-MME after finetuning compared to before. 
A method which retains general performance after counting-specific finetuning will have  $\Delta \approx 0$.  
Additional details are included in the appendix.

\vspace{-3mm}
\subsection{Main results}
Our main results are summarized in \cref{tab:main}. 
We observe that \approach~can improve counting in different backbones.
\cref{tab:task-wise-videomme}, and the `Video-MME General' columns in \cref{tab:main} confirm that this improvement comes without sacrificing general capabilities ($\Delta \approx 0$), unlike Vanilla finetuning.
We think this is because of the residual nature of our approach - residual correction for domain adaptation is known to retain source domain performance~\cite{rg-gait, residual_correction2}.

\approach~generally improves counting metrics over baselines. 
RMSE/OBZE fluctuate slightly in a few cases.
We think that MAE is more informative here since RMSE is sensitive to outliers, and OBZE gives the same penalty to an error of 3 and 100.
Consistent improvements in MAE/OBOE, and overall average improvements in all metrics show that ETCounts can count better than the baselines.


\textbf{MVBench evaluation}. 
The original InternVideo2.5 model achieves 73.6\%, and 
the \approach-enhanced version achieves a similar 73.4\%, showing that general performance is retained while improving counting.
Detailed results on MVBench~\cite{mvbench} are in the appendix.

\textbf{CountLLM discussion.}
We observe that Count-LLM is a counting-specific model unable to perform general video tasks. 
This is probably because of the periodicity queries and a periodicity transformer architecture, as well as the training strategy which constrains the output to purely numeric responses like \texttt{[0021, 0, 1]}. 
As a result, we are unable to evaluate this model on general VQA tasks.

\begin{table*}[t]
\centering
\resizebox{0.75\linewidth}{!}{%
\begin{tabular}{c|ccc|ccc}
\multicolumn{1}{l|}{} & \multicolumn{3}{c|}{\textbf{InternVideo2.5}}                       & \multicolumn{3}{c}{\textbf{VideoChat-Flash}}                        \\ 
\cline{2-7}
\textbf{Task Type}    & \textbf{Original} & \textbf{Vanilla FT} & \textbf{ETCounts} & \textbf{Original} & \textbf{Vanilla FT} & \textbf{ETCounts}  \\ 
\hline
Counting Problem\tablefootnote{This is different from the counting task in \cref{tab:main}, as answer choices are provided in this full Video-MME evaluation.}      & 39.6              & 31.0                       & 42.9              & 42.90             & 30.24                      & 45.28              \\
Temporal Reasoning    & 48.6              & 38.4                       & 48.6              & 51.98             & 49.15                      & 50.85              \\
Object Reasoning      & 57.5              & 59.0                       & 56.8              & 59.69             & 55.73                      & 59.69              \\
Action Reasoning      & 56.1              & 54.0                       & 58.3              & 53.68             & 51.23                      & 51.93              \\
Action Recognition    & 62.9              & 60.7                       & 61.3              & 65.18             & 61.98                      & 66.13              \\
Temporal Perception   & 69.1              & 65.5                       & 67.3              & 78.18             & 69.09                      & 80.00              \\
Object Recognition    & 69.2              & 68.9                       & 69.5              & 68.64             & 63.28                      & 67.80              \\
OCR Problems          & 70.5              & 70.5                       & 71.2              & 64.75             & 48.2                       & 66.19              \\
Spatial Perception    & 72.2              & 72.2                       & 74.1              & 66.67             & 66.67                      & 64.81              \\
Attribute Perception  & 76.1              & 74.8                       & 76.1              & 76.58             & 69.37                      & 78.38              \\
Spatial Reasoning     & 75.0              & 78.6                       & 78.6              & 75.00             & 82.14                      & 75.00              \\
Information Synopsis  & 78.0              & 76.8                       & 78.6              & 78.95             & 74.61                      & 77.71              \\ 
\hline
\textbf{Overall}      & \textbf{62.7}     & \textbf{60.7}              & \textbf{63.2}     & \textbf{63.48}    & \textbf{57.74}             & \textbf{63.33}    
\end{tabular}
}
\caption{
Task-wise performance analysis on the Video-MME benchmark. This reveals that current Video-LLMs struggle in counting compared to other general VQA tasks.
Vanilla FT refers to simple finetuning of the models on \dataset, which causes a slight drop in overall performance. 
Using \approach~mitigates this drop while improving counting performance. 
}
\label{tab:task-wise-videomme}
\vspace{-4mm}
\end{table*}



\subsection{Analysis and Ablations}
\label{sec:ablations}
We describe our ablations and analyses here, along with more details about previously mentioned experiments. 
Unless stated otherwise, all of these are performed with \approach~with InternVideo2.5 on \dataset.

\textbf{Why target Token-Merging?}
In \cref{sec:intro}, we discussed a diagnostic experiment which points towards token-merging being one of the causes of lower counting performance in existing Video-LLMs. We provide the details here.

We took the original InternVideo2.5 model and modified its inference to reduce merging to 25\% of the original. 
To accommodate the resulting 4X increase in tokens in our GPU, we sample $n=32$ (opposed to the usual $n=128$) frames from the input video and evaluate this model on the Video-MME Count set.
With $n=32$ frames, the original model achieves 22.3\% accuracy and the modified `less-merging' version achieves 31.7\%. 
Taking it a step further, we remove token merging entirely. To balance the increase in tokens, we further reduce $n=8$. Even with less video frames, the `no-merging' model achieves 24.4\% accuracy which is higher than the original model's 22.3\% with $n=32$.
Note that these runs have the exact same token count.
The fact that reducing token merging can improve counting performance, with the same token count, hints that token merging may be one of the causes for poor counting in Video-LLMs.

\textbf{Effect of dynamic weighting.}
In our proposed method, we use a gating network $G$ to compute the residual weighting factor $\alpha$ dynamically for each query $q$. 
\cref{tab:enhancement-ablation} compares a version of the model without this gating network - a `Static Residual' version, where the weight $\alpha$ is a fixed hyperparameter determined by grid search (see appendix). 
We observe that having a dynamic weight dependent on the query performs better than a static weight.

\textbf{Token Enhancement Method.}
We use residual correction to combine the SSM information with the visual tokens.
In this section, we experiment with different methods for fusing information from these two modalities. 
\textbf{Concat} feature fusion refers to simple concatenation of these two feature into a single vector and using an MLP to project this back to the token dimension. Concatenation and linear projection is a common technique to fuse two types of information~\cite{occ_aware, concat3, mimicgait}.  
\textbf{FiLM}, or Feature-wise Linear Modulation~\cite{film}, is another method developed for feature fusion in visual reasoning. 
It consists of feature-wise affine transformations, where one feature acts as conditioning and the other feature is enhanced with this information using MLPs.
The results of using both of these fusion techniques on our task are summarized in \cref{tab:enhancement-ablation}, and we observe that residual token enhancement performs better than these. 


\textbf{SSM feature bottleneck.}
We experiment with different bottleneck dimensions $d_b$ of the SSM feature in \cref{tab:bottleneck-dim}.
Recall that $d_b$ is the size of the compressed SSM feature, controlling the amount of information the network can extract from the SSM. 
We observe that $d_b$ = 256 yields a smaller representation of the SSM which might be insufficient; and increasing $d_b$ does not help after a point as a larger SSM feature could be too confusing for the model. 

\begin{table}
        \centering
        \begin{tabular}{c|cc}
            \textbf{Bottleneck} $d_b$ & \textbf{MAE}  & \textbf{OBOE}  \\ 
            \hline
            256            & 0.5  & 0.73  \\
            512            &\textbf{ 0.41} & \textbf{0.66}  \\
            1024           & 0.43 & 0.68  
        \end{tabular}
        \vspace{-2mm}
        \caption{Effect of the SSM bottleneck dimension $d_b$. A balance is needed to capture information without confusing the model.}
        \label{tab:bottleneck-dim}
        \vspace{-2mm}
\end{table}
\begin{table}[t]
\centering
    \begin{tabular}{c|cc} 
        \textbf{Token enhancement} & \textbf{MAE} & \textbf{OBOE} \\ 
        \hline
        Concat            & 0.64 & 0.79 \\
        FiLM              & 0.63 & 0.78 \\
        Static Residual   & 0.45 & 0.71 \\
        \textbf{Dynamic Residual} & \textbf{0.41} & \textbf{0.66} 
    \end{tabular}
    \vspace{-2mm}
    \caption{Comparison of methods to fuse SSM and visual tokens. The dynamic residual method performs the best.}
    \vspace{-5mm}
\label{tab:enhancement-ablation}
\end{table}

\textbf{Effect of Q-Count training on general video understanding.}
As mentioned in \cref{sec:dataset}, finetuning Video-LLMs on traditional RAC datasets can lead to forgetting of general video understanding capabilities.
Specifically, finetuning InternVideo2.5 on RepCount reduced the Video-MME performance from 62.7\% to 54.2\% - a drop of 8.5 points. 
However, finetuning on \dataset~instead caused this number to become 60.7\%, a drop of just 2 points.
This indicates that the longer and diverse videos in \dataset~help the model preserve more of its general capabilities compared to RAC datasets.
However, performance still dropping 
indicates that the dataset is not the only reason for forgetting--motivating us to design the self-similarity framework.  






\vspace{-2mm}


\section{Future Work and Conclusion}
\vspace{-1mm}

We use single-channel SSMs in this work, which can only capture simple cosine similarity between visual tokens. 
However, `similarity' is a multi-dimensional concept, where two objects/events can be similar along one axis (e.g, color) and different across another (e.g, shape). To capture these nuances in the SSM, a multi-channel SSM may be explored in future work.
Currently, the dynamic residual weight is predicted through mean-pooling of query tokens $q$. While this is enough to improve performance, this can be further optimized by processing $q$ through a sequential model like a transformer, to gain a finer understanding of the query semantics.
Lastly, our approach merely predicts an answer to the query without explaining the prediction. Such explanations for the count—possibly in the form of temporal grounding, or chain-of-thought reasoning—can make the responses more trustworthy. It should be noted that \dataset~already contains these grounding or step-wise counting annotations, and we leave it to future work to utilize these to enhance the explainability of counting.


\textbf{Conclusion.}
In this work, we address the challenge of counting in Video-LLMs.
We propose \approach, a model-agnostic framework that recovers fine-grained information lost during token merging.
We utilize self-similarity to capture fine grained token-level similarities before this information is lost to token merging.
Next, we re-inject this information through a dynamic residual correction framework to improve counting performance without compromising other video reasoning tasks.
We demonstrate the effectiveness of the method on a query-based counting task by curating \dataset, a video counting dataset featuring longer videos with multiple actions. 
Lastly, we perform extensive counting and general VQA evaluations with different Video-LLM backbones on Video-MME and MVBench to demonstrate the effectiveness of our method.




{
    \small
    \bibliographystyle{ieeenat_fullname}
    \bibliography{main}

@String(CVPR  = {IEEE Conf. Comput. Vis. Pattern Recog.})

@String(ICCV  = {Int. Conf. Comput. Vis.})

@String(ICLR  = {Int. Conf. Learn. Represent.})

@String(BMVC  = {Brit. Mach. Vis. Conf.})

@String(ICASSP=	{ICASSP})

@String(CVPR  = {CVPR})

@String(ICCV  = {ICCV})

@String(ICLR  = {ICLR})

@String(BMVC  =	{BMVC})

@misc{forgetting1,
      title={A Comprehensive Survey of Forgetting in Deep Learning Beyond Continual Learning}, 
      author={Zhenyi Wang and Enneng Yang and Li Shen and Heng Huang},
      year={2024},
      eprint={2307.09218},
      archivePrefix={arXiv},
      primaryClass={cs.LG},
      url={https://arxiv.org/abs/2307.09218}, 
}

@misc{forgetting2,
      title={Catastrophic Forgetting in Deep Learning: A Comprehensive Taxonomy}, 
      author={Everton L. Aleixo and Juan G. Colonna and Marco Cristo and Everlandio Fernandes},
      year={2023},
      eprint={2312.10549},
      archivePrefix={arXiv},
      primaryClass={cs.LG},
      url={https://arxiv.org/abs/2312.10549}, 
}

@INPROCEEDINGS{ssm1,
  author={Vasant Gothe, Sourabh and Rajkumar Vachhani, Jayesh and Khurana, Rishabh and Kashyap, Pranay},
  booktitle={ICASSP 2023 - 2023 IEEE International Conference on Acoustics, Speech and Signal Processing (ICASSP)}, 
  title={Self-Similarity is all You Need for Fast and Light-Weight Generic Event Boundary Detection}, 
  year={2023},
  volume={},
  number={},
  pages={1-5},
  doi={10.1109/ICASSP49357.2023.10096176}}

@INPROCEEDINGS{ssm2,
  author={Shechtman, Eli and Irani, Michal},
  booktitle={2007 IEEE Conference on Computer Vision and Pattern Recognition}, 
  title={Matching Local Self-Similarities across Images and Videos}, 
  year={2007},
  volume={},
  number={},
  pages={1-8},
  doi={10.1109/CVPR.2007.383198}}

@misc{videochatflash,
    title={VideoChat-Flash: Hierarchical Compression for Long-Context Video Modeling},
    author={Xinhao Li and Yi Wang and Jiashuo Yu and Xiangyu Zeng and Yuhan Zhu and Haian Huang and Jianfei Gao and Kunchang Li and Yinan He and Chenting Wang and Yu Qiao and Yali Wang and Limin Wang},
    year={2024},
    eprint={2501.00574},
    archivePrefix={arXiv},
    primaryClass={cs.CV}
}

@article{internvideo,
  title={InternVideo2.5: Empowering Video MLLMs with Long and Rich Context Modeling},
  author={Wang, Yi and Li, Xinhao and Yan, Ziang and He, Yinan and Yu, Jiashuo and Zeng, Xiangyu and Wang, Chenting and Ma, Changlian and Huang, Haian and Gao, Jianfei and Dou, Min and Chen, Kai and Wang, Wenhai and Qiao, Yu and Wang, Yali and Wang, Limin},
  journal={arXiv preprint arXiv:2501.12386},
  year={2025}
}

@misc{countllm,
      title={CountLLM: Towards Generalizable Repetitive Action Counting via Large Language Model}, 
      author={Ziyu Yao and Xuxin Cheng and Zhiqi Huang and Lei Li},
      year={2025},
      eprint={2503.17690},
      archivePrefix={arXiv},
      primaryClass={cs.CV},
      url={https://arxiv.org/abs/2503.17690}, 
}

@inproceedings{ucfrep,
title={Context-aware and scale-insensitive temporal repetition counting},
author={Zhang, Huaidong and Xu, Xuemiao and Han, Guoqiang and He, Shengfeng},
booktitle={Proceedings of the IEEE/CVF Conference on Computer Vision and Pattern Recognition},
pages={670--678},
year={2020}
}

@misc{ovr,
      title={OVR: A Dataset for Open Vocabulary Temporal Repetition Counting in Videos}, 
      author={Debidatta Dwibedi and Yusuf Aytar and Jonathan Tompson and Andrew Zisserman},
      year={2024},
      eprint={2407.17085},
      archivePrefix={arXiv},
      primaryClass={cs.CV},
      url={https://arxiv.org/abs/2407.17085}, 
}

@misc{rg-gait,
      title={Mind the Gap: Bridging Occlusion in Gait Recognition via Residual Gap Correction}, 
      author={Ayush Gupta and Siyuan Huang and Rama Chellappa},
      year={2025},
      eprint={2507.10978},
      archivePrefix={arXiv},
      primaryClass={cs.CV},
      url={https://arxiv.org/abs/2507.10978}, 
}

@article{residual_correction2,
  author={Li, Song and Liu, Chen-Hui and Lin, Qi and Wen, Qi and Su, Liyuan and Huang, Guang-Bin and Ding, Zhengming},
  journal={IEEE Transactions on Pattern Analysis and Machine Intelligence}, 
  title={Deep Residual Correction Network for Partial Domain Adaptation}, 
  year={2021},
  volume={43},
  number={7},
  pages={2329-2344},
  doi={10.1109/TPAMI.2020.2964173}
}

@misc{film,
      title={FiLM: Visual Reasoning with a General Conditioning Layer}, 
      author={Ethan Perez and Florian Strub and Harm de Vries and Vincent Dumoulin and Aaron Courville},
      year={2017},
      eprint={1709.07871},
      archivePrefix={arXiv},
      primaryClass={cs.CV},
      url={https://arxiv.org/abs/1709.07871}, 
}

@misc{similarity_token_merging,
      title={Token Merging: Your ViT But Faster}, 
      author={Daniel Bolya and Cheng-Yang Fu and Xiaoliang Dai and Peizhao Zhang and Christoph Feichtenhofer and Judy Hoffman},
      year={2023},
      eprint={2210.09461},
      archivePrefix={arXiv},
      primaryClass={cs.CV},
      url={https://arxiv.org/abs/2210.09461}, 
}

@misc{repnet_clarification,
      title={A Short Note on Evaluating RepNet for Temporal Repetition Counting in Videos}, 
      author={Debidatta Dwibedi and Yusuf Aytar and Jonathan Tompson and Pierre Sermanet and Andrew Zisserman},
      year={2024},
      eprint={2411.08878},
      archivePrefix={arXiv},
      primaryClass={cs.CV},
      url={https://arxiv.org/abs/2411.08878}, 
}

@misc{videomme,
author = {Fu, Chaoyou and Dai, Yuhan and Luo, Yondong and Li, Lei and Ren, Shuhuai and Zhang, Renrui and Wang, Zihan and Zhou, Chenyu and Shen, Yongkui and Zhang, Mengdan and Chen, Peixian and Li, Yanwei and Lin, Shaohui and Zhao, Sirui and Li, Ke and Xu, Tong and Zheng, Xiawu and Chen, Enhong and Ji, Rongrong and Sun, Xing},
year = {2024},
month = {05},
pages = {},
title = {Video-MME: The First-Ever Comprehensive Evaluation Benchmark of Multi-modal LLMs in Video Analysis},
doi = {10.48550/arXiv.2405.21075}
}

@misc{mvbench,
      title={MVBench: A Comprehensive Multi-modal Video Understanding Benchmark}, 
      author={Kunchang Li and Yali Wang and Yinan He and Yizhuo Li and Yi Wang and Yi Liu and Zun Wang and Jilan Xu and Guo Chen and Ping Luo and Limin Wang and Yu Qiao},
      year={2024},
      eprint={2311.17005},
      archivePrefix={arXiv},
      primaryClass={cs.CV},
      url={https://arxiv.org/abs/2311.17005}, 
}

@misc{repnet,
      title={Counting Out Time: Class Agnostic Video Repetition Counting in the Wild}, 
      author={Debidatta Dwibedi and Yusuf Aytar and Jonathan Tompson and Pierre Sermanet and Andrew Zisserman},
      year={2020},
      eprint={2006.15418},
      archivePrefix={arXiv},
      primaryClass={cs.CV},
      url={https://arxiv.org/abs/2006.15418}, 
}

@inproceedings{siandso,
  title={Repetitive activity counting by sight and sound},
  author={Zhang, Yunhua and Shao, Ling and Snoek, Cees GM},
  booktitle={Proceedings of the IEEE/CVF conference on computer vision and pattern recognition},
  pages={14070--14079},
  year={2021}
}

@inproceedings{transrac,
  title={Transrac: Encoding multi-scale temporal correlation with transformers for repetitive action counting},
  author={Hu, Huazhang and Dong, Sixun and Zhao, Yiqun and Lian, Dongze and Li, Zhengxin and Gao, Shenghua},
  booktitle={Proceedings of the IEEE/CVF conference on computer vision and pattern recognition},
  pages={19013--19022},
  year={2022}
}

@inproceedings{li2023full_counting,
  title={Full resolution repetition counting},
  author={Li, Jianing and Chen, Bowen and Wang, Zhiyong and Liu, Honghai},
  booktitle={International Conference on Intelligent Robotics and Applications},
  pages={563--574},
  year={2023},
  organization={Springer}
}

@inproceedings{mfl,
  title={Repetitive action counting with motion feature learning},
  author={Li, Xinjie and Xu, Huijuan},
  booktitle={Proceedings of the IEEE/CVF Winter Conference on Applications of Computer Vision},
  pages={6499--6508},
  year={2024}
}

@inproceedings{ESCounts,
  title={Every shot counts: Using exemplars for repetition counting in videos},
  author={Sinha, Saptarshi and Stergiou, Alexandros and Damen, Dima},
  booktitle={Proceedings of the Asian Conference on Computer Vision},
  pages={3056--3073},
  year={2024}
}

@misc{internlm2,
      title={InternLM2 Technical Report}, 
      author={Zheng Cai and Maosong Cao and Haojiong Chen and Kai Chen and Keyu Chen et. al},
      year={2024},
      eprint={2403.17297},
      archivePrefix={arXiv},
      primaryClass={cs.CL},
      url={https://arxiv.org/abs/2403.17297}, 
}

@misc{vicuna2023,
    title = {Vicuna: An Open-Source Chatbot Impressing GPT-4 with 90\%* ChatGPT Quality},
    url = {https://lmsys.org/blog/2023-03-30-vicuna/},
    author = {Chiang, Wei-Lin and Li, Zhuohan and Lin, Zi and Sheng, Ying and Wu, Zhanghao and Zhang, Hao and Zheng, Lianmin and Zhuang, Siyuan and Zhuang, Yonghao and Gonzalez, Joseph E. and Stoica, Ion and Xing, Eric P.},
    month = {March},
    year = {2023}
}

@misc{internvit,
      title={Expanding Performance Boundaries of Open-Source Multimodal Models with Model, Data, and Test-Time Scaling}, 
      author={Zhe Chen and Weiyun Wang and Yue Cao and Yangzhou Liu and Zhangwei Gao and Erfei Cui and Jinguo Zhu and Shenglong Ye and Hao Tian and Zhaoyang Liu and Lixin Gu and Xuehui Wang and Qingyun Li and Yimin Ren and Zixuan Chen and Jiapeng Luo and Jiahao Wang and Tan Jiang and Bo Wang and Conghui He and Botian Shi and Xingcheng Zhang and Han Lv and Yi Wang and Wenqi Shao and Pei Chu and Zhongying Tu and Tong He and Zhiyong Wu and Huipeng Deng and Jiaye Ge and Kai Chen and Kaipeng Zhang and Limin Wang and Min Dou and Lewei Lu and Xizhou Zhu and Tong Lu and Dahua Lin and Yu Qiao and Jifeng Dai and Wenhai Wang},
      year={2025},
      eprint={2412.05271},
      archivePrefix={arXiv},
      primaryClass={cs.CV},
      url={https://arxiv.org/abs/2412.05271}, 
}

@INPROCEEDINGS{pedestrian-count,
  author={Liu, Xinyan and Li, Guorong and Qi, Yuankai and Yan, Ziheng and Han, Zhenjun and van den Hengel, Anton and Yang, Ming-Hsuan and Huang, Qingming},
  booktitle={2024 IEEE/CVF Conference on Computer Vision and Pattern Recognition (CVPR)}, 
  title={Weakly Supervised Video Individual Counting}, 
  year={2024},
  volume={},
  number={},
  pages={19228-19237},
  doi={10.1109/CVPR52733.2024.01819}}

@misc{multimodal1,
      title={The Evolution of Multimodal Model Architectures}, 
      author={Shakti N. Wadekar and Abhishek Chaurasia and Aman Chadha and Eugenio Culurciello},
      year={2024},
      eprint={2405.17927},
      archivePrefix={arXiv},
      primaryClass={cs.AI},
      url={https://arxiv.org/abs/2405.17927}, 
}

@article{videollama2,
  title={VideoLLaMA 2: Advancing Spatial-Temporal Modeling and Audio Understanding in Video-LLMs},
  author={Cheng, Zesen and Leng, Sicong and Zhang, Hang and Xin, Yifei and Li, Xin and Chen, Guanzheng and Zhu, Yongxin and Zhang, Wenqi and Luo, Ziyang and Zhao, Deli and Bing, Lidong},
  journal={arXiv preprint arXiv:2406.07476},
  year={2024},
  url = {https://arxiv.org/abs/2406.07476}
}

@article{multimodal2,
   title={A survey on multimodal large language models},
   volume={11},
   ISSN={2053-714X},
   url={http://dx.doi.org/10.1093/nsr/nwae403},
   DOI={10.1093/nsr/nwae403},
   number={12},
   journal={National Science Review},
   publisher={Oxford University Press (OUP)},
   author={Yin, Shukang and Fu, Chaoyou and Zhao, Sirui and Li, Ke and Sun, Xing and Xu, Tong and Chen, Enhong},
   year={2024},
   month=nov }

@misc{clip,
      title={Learning Transferable Visual Models From Natural Language Supervision}, 
      author={Alec Radford and Jong Wook Kim and Chris Hallacy and Aditya Ramesh and Gabriel Goh and Sandhini Agarwal and Girish Sastry and Amanda Askell and Pamela Mishkin and Jack Clark and Gretchen Krueger and Ilya Sutskever},
      year={2021},
      eprint={2103.00020},
      archivePrefix={arXiv},
      primaryClass={cs.CV},
      url={https://arxiv.org/abs/2103.00020}, 
}

@misc{llama,
      title={LLaMA: Open and Efficient Foundation Language Models}, 
      author={Hugo Touvron and Thibaut Lavril and Gautier Izacard and Xavier Martinet and Marie-Anne Lachaux and Timothée Lacroix and Baptiste Rozière and Naman Goyal and Eric Hambro and Faisal Azhar and Aurelien Rodriguez and Armand Joulin and Edouard Grave and Guillaume Lample},
      year={2023},
      eprint={2302.13971},
      archivePrefix={arXiv},
      primaryClass={cs.CL},
      url={https://arxiv.org/abs/2302.13971}, 
}

@misc{reasoning-llm1,
      title={Reasoning Abilities of Large Language Models: In-Depth Analysis on the Abstraction and Reasoning Corpus}, 
      author={Seungpil Lee and Woochang Sim and Donghyeon Shin and Wongyu Seo and Jiwon Park and Seokki Lee and Sanha Hwang and Sejin Kim and Sundong Kim},
      year={2024},
      eprint={2403.11793},
      archivePrefix={arXiv},
      primaryClass={cs.CL},
      url={https://arxiv.org/abs/2403.11793}, 
}

@inproceedings{
reasoning-llm2,
title={Enhancing and Evaluating Logical Reasoning Abilities of Large Language Models},
author={Shujie Deng and Honghua Dong and Xujie Si},
booktitle={ICLR 2024 Workshop on Secure and Trustworthy Large Language Models},
year={2024},
url={https://openreview.net/forum?id=xw06d8NQAd}
}

@INPROCEEDINGS{ped-count2,
  author={Yang, Yi-Le and Gao, Wei-Wei},
  booktitle={2019 3rd International Conference on Electronic Information Technology and Computer Engineering (EITCE)}, 
  title={A Method of Pedestrians Counting Based on Deep Learning}, 
  year={2019},
  volume={},
  number={},
  pages={2010-2013},
  doi={10.1109/EITCE47263.2019.9094838}}

@article{ped-count3,
title = {A novel framework for crowd counting using video and audio},
journal = {Computers and Electrical Engineering},
volume = {109},
pages = {108754},
year = {2023},
issn = {0045-7906},
doi = {https://doi.org/10.1016/j.compeleceng.2023.108754},
url = {https://www.sciencedirect.com/science/article/pii/S0045790623001787},
author = {Yi Zou and Weidong Min and Haoyu Zhao and Qing Han},
}

@INPROCEEDINGS{vehicle-count1,
  author={Kuntintara, Wichukorn and Lertniphonphan, Kanokphan and Siricharoen, Punnarai},
  booktitle={2022 Asia-Pacific Signal and Information Processing Association Annual Summit and Conference (APSIPA ASC)}, 
  title={Multi-class Vehicle Counting System for Multi-view Traffic Videos}, 
  year={2022},
  volume={},
  number={},
  pages={1-5},
  doi={10.23919/APSIPAASC55919.2022.9980202}}

@ARTICLE{vehicle-count2,
AUTHOR={Lin, Haojia  and Yuan, Zhilu  and He, Biao  and Kuai, Xi  and Li, Xiaoming  and Guo, Renzhong },      
TITLE={A Deep Learning Framework for Video-Based Vehicle Counting},     
JOURNAL={Frontiers in Physics},    
VOLUME={Volume 10 - 2022},
YEAR={2022},
URL={https://www.frontiersin.org/journals/physics/articles/10.3389/fphy.2022.829734},
DOI={10.3389/fphy.2022.829734},
ISSN={2296-424X},
}

@article{resnet,
  title={Deep Residual Learning for Image Recognition},
  author={Kaiming He and X. Zhang and Shaoqing Ren and Jian Sun},
  journal={2016 IEEE Conference on Computer Vision and Pattern Recognition (CVPR)},
  year={2015},
  pages={770-778},
  url={https://api.semanticscholar.org/CorpusID:206594692}
}

@inproceedings{occ_aware,
title = "You Can Run but not Hide: Improving Gait Recognition with Intrinsic Occlusion Type Awareness",
author={Gupta, Ayush and Chellappa, Rama},
year = "2024",
month = jan,
day = "3",
doi = "10.1109/WACV57701.2024.00579",
language = "English (US)",
series = "Proceedings - 2024 IEEE Winter Conference on Applications of Computer Vision, WACV 2024",
publisher = "Institute of Electrical and Electronics Engineers Inc.",
pages = "5881--5890",
booktitle = "Proceedings - 2024 IEEE Winter Conference on Applications of Computer Vision, WACV 2024",
}

@InProceedings{mimicgait,
    author    = {Gupta, Ayush and Chellappa, Rama},
    title     = {MimicGait: A Model Agnostic Approach for Occluded Gait Recognition using Correlational Knowledge Distillation},
    booktitle = {Proceedings of the Winter Conference on Applications of Computer Vision (WACV)},
    month     = {February},
    year      = {2025},
    pages     = {4757-4766}
}

@inproceedings{concat3,
  title={VSE++: Improving Visual-Semantic Embeddings with Hard Negatives},
  author={Faghri, Fartash and Fleet, David J and Kiros, Jamie Ryan and Fidler, Sanja},
  booktitle = {Proceedings of the British Machine Vision Conference ({BMVC})},
  url = {https://github.com/fartashf/vsepp},
  year={2018}
}

@article{multi-repcount,
author = {Zhao, Zhengqi and Huang, Xiaohu and Zhou, Hao and Yao, Kun and Ding, Errui and Wang, Jingdong and Wang, Xinggang and Liu, Wenyu and Bin, Feng},
title = {Skim then Focus: Integrating Contextual and Fine-grained Views for Repetitive Action Counting},
year = {2025},
issue_date = {Sep 2025},
publisher = {Kluwer Academic Publishers},
address = {USA},
volume = {133},
number = {9},
issn = {0920-5691},
url = {https://doi.org/10.1007/s11263-025-02471-x},
doi = {10.1007/s11263-025-02471-x},
journal = {Int. J. Comput. Vision},
month = jun,
pages = {6347–6361},
numpages = {15}
}

@misc{chatunivi,
      title={Chat-UniVi: Unified Visual Representation Empowers Large Language Models with Image and Video Understanding}, 
      author={Peng Jin and Ryuichi Takanobu and Wancai Zhang and Xiaochun Cao and Li Yuan},
      year={2024},
      eprint={2311.08046},
      archivePrefix={arXiv},
      primaryClass={cs.CV},
      url={https://arxiv.org/abs/2311.08046}, 
}

@misc{videollama,
      title={Video-LLaMA: An Instruction-tuned Audio-Visual Language Model for Video Understanding}, 
      author={Hang Zhang and Xin Li and Lidong Bing},
      year={2023},
      eprint={2306.02858},
      archivePrefix={arXiv},
      primaryClass={cs.CL},
      url={https://arxiv.org/abs/2306.02858}, 
}

@InProceedings{grad_curl_repeat,
author = {Runia, Tom F. H. and Snoek, Cees G. M. and Smeulders, Arnold W. M.},
title = {Real-World Repetition Estimation by Div, Grad and Curl},
booktitle = {Proceedings of the IEEE Conference on Computer Vision and Pattern Recognition (CVPR)},
month = {June},
year = {2018}
}

@InProceedings{live_repetition,
author = {Levy, Ofir and Wolf, Lior},
title = {Live Repetition Counting},
booktitle = {Proceedings of the IEEE International Conference on Computer Vision (ICCV)},
month = {December},
year = {2015}
}
}

\clearpage


\setcounter{page}{1}


\maketitlesupplementary


\section{Overview}
In this supplementary material, we aim to provide more specific details about the method and its implementation.
We start with providing additional details about the \dataset~dataset and the evaluation metrics used. We then provide backbone-specific details about token grouping, followed by additional details about implementation and evaluation. We also describe the changes made to the CountLLM model to adapt it to the query-based counting task. Further, we provide a comprehensive list of the hyperparameters used for training \approach~with different Video-LLMs. 

We also provide additional experimental results in this appendix, to gain further insights into the developed method. Firstly, we provide some qualitative failure cases of \approach, along with potential reasons behind these failures. 
We provide results on the RepCount dataset for the RAC task, along with detailed task-wise evaluation on the general video benchmark MVBench. 
We also include an ablation on the number of sampled frames in the Video-MME benchmark. We conclude by discussing the compute costs of analysing SSMs in our method. 


\section{\dataset~additional details}

As mentioned in the main paper, the \dataset~dataset is created by stitching together multiple single-activity video clips taken from RepCount~\cite{transrac}.
The distribution of the number of clips per video is shown in \cref{fig:data_stats_only} of the main paper. 
To stitch together two videos, we simply concatenate the video frames along the temporal dimension. However, to increase the diversity in the transitions, we sometimes include a `random pause' type of stitching - where we either repeat the last frame of the previous video, or introduce complete black frames. The length of this pause is randomly sampled from 1.0s to 2.0s each time it is introduced. We set the probability of the pause being introduced at a transition to 0.3. 
Naturally, a pause does not contribute to any action counts or repetitions. 

We also show the distribution of the ground truth counts for all queries in \cref{fig:data_stats_only} of the main paper. This is the total number of repetitions of the desired action for each query.
It can be observed that lower counts ($\leq 8$) are more common than higher counts ($\geq 20$).
This is also true for traditional RAC datasets~\cite{transrac, repnet, ovr}, which have a long-tailed distribution of ground truth counts.
We think that in a practical scenario, lower count actions would be more prevalent than higher count repetitions. However, we avoid a long-tailed distribution and try to keep a uniform distribution to ensure sufficient diversity in the dataset.


\begin{figure*}[t]
    \centering
    \includegraphics[width=\linewidth]{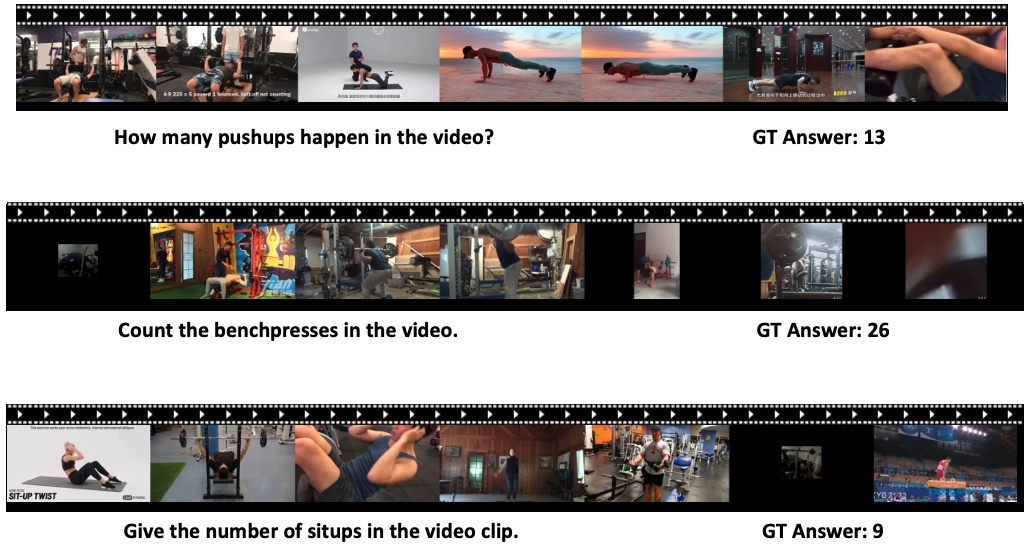}
    \caption{More example videos and corresponding queries from the \dataset~dataset. The videos are created by stitching together multiple single action video clips, to generate a longer and more complex video containing multiple actions. A model must identify each action, count the relevant repetitions, and add up the counts to correctly answer the query.}
    \label{fig:more_dataset_samples}
\end{figure*}

\section{Video-MME additional details}
\label{sec:videomme-details}
While \dataset~is specifically designed for query-based multi-action counting, we note that Video-MME~\cite{videomme} already contains a diverse set of counting-style questions beyond simple repetition counting, which further supports its use for evaluating the validity of our approach.

We highlight some examples of varying counting relevant tasks present in Video-MME:
\begin{itemize}
    \item \textbf{Switching subjects.} Some questions require attributing and counting actions separately for different subjects in the same video. For example, QIDs 443-1 and 443-2 ask about the action counts of two different players in the same video, requiring the model to correctly attribute each action to the relevant subject before counting.
    \item \textbf{Temporal presence counting.} Some questions require counting the number of entities present at a specific point in time, rather than counting repeated actions. For example, QID 130-1 asks for the number of individuals present in a store at a given time.
    \item \textbf{Tracking/re-identification-style counting.} Some questions require re-identifying a subject across cuts or gaps in the video and counting occurrences of an event involving them. For example, QID 861-2 asks how many times a traveler reunites with another character across scene cuts in a long video.
\end{itemize}

These examples show that Video-MME already evaluates a comprehensive range of counting-style problems beyond the multi-action repetition counting targeted by \dataset, further supporting the external validity of our reported results on this benchmark.

\section{Evaluation metrics}
\label{sec:metric-define}
We evaluate the counting task using four standard metrics: Mean Absolute Error (MAE), Off-by-One Error (OBOE),
Off-by-Zero Error (OBZE), and Root Mean Squared Error
(RMSE).

For a ground-truth count $c_i$ and a predicted count $\hat{c}_i$ for the i-th query, the metrics are defined as:
\nopagebreak
\begin{align}
\text{MAE} &= \frac{1}{N} \sum_{i=1}^N \frac{\left| \hat{c}_i - c_i \right|}{c_i + \epsilon} \\
\text{OBOE} &= 1 - \frac{1}{N} \sum_{i=1}^N \mathbf{1}\left( \left| \hat{c}_i - c_i \right| \leq 1 \right) \\
\text{OBZE} &= 1 - \frac{1}{N} \sum_{i=1}^N \mathbf{1}\left( \hat{c}_i = c_i \right) \\
\text{RMSE} &= \sqrt{\frac{1}{N} \sum_{i=1}^N \left( \hat{c}_i - c_i \right)^2}
\end{align}

where \textbf{1} is a step function which evaluates to 1 if the condition is true, and 0 otherwise. $\epsilon = 0.1$ prevents a divide by zero error~\cite{repnet_clarification}.
Note that Mean Absolute Error is a confusing term, since MAE it as actually normalized error instead of absolute error. However, we keep the naming consistent with current literature to avoid confusion~\cite{transrac, repnet, repnet_clarification, countllm}.

\section{Backbone specific details about \approach}
\label{sec:backbone-specific-details}
In the main paper, we describe the general idea of using SSMs to recover the information lost during token merging. \cref{fig:framework} and \cref{sec:method} describe a general framework about how \approach can be implemented in Video-LLMs by identifying some type of implicit grouping of tokens into `bags'.
Recall that each bag comprises of tokens which may be merged with each other, and there is an SSM generated for each bag. 
Since we try our approach with three models, each having their own way of token merging, there are some differences between how this method works with each.
As such, we need to define what is a `bag' of tokens differently for each model.
We discuss these backbone-specific details for InternVideo2.5, VideoChat-Flash and CountLLM in this section.

\subsection{InternVideo2.5.}
As described in \cref{sec:ablations} of the main paper, InternVideo2.5 uses a `temporal span' to create an initial grouping of tokens.
Within each group, a bipartite soft matching process is applied to reduce the token count.
Specifically, a bipartite graph is constructed with each token representing a node in the graph. Edges are drawn between the top $k$\footnote{$k$ is decided dynamically for each iteration, based on the target token count.} pairs of most similar tokens, decided by cosine similarity.
The nodes connected by edges are merged into one token, using ToMe~\cite{similarity_token_merging}.
Doing this bipartite soft matching over multiple iterations reduces the number of tokens until a target token count is reached.\footnote{InternVideo2.5 uses a target token count of 64 per temporal span group.}

To implement ETCounts within the InternVideo2.5 framework, we keep track of which nodes/tokens were connected with edges in the graph during the iterative bipartite matching process.
In the end, all the tokens which were connected by an edge at any point across all iterations are put in the same `bag', and an SSM is computed for each bag.

\subsection{VideoChat-Flash.}
The grouping process in the VideoChat-Flash model is relatively straightforward.
This model splits the video into a fixed number of $N_c$ equally sized clips~\cite{videochatflash}, and also uses cosine similarity to determine the most similar tokens.
These tokens are mean-pooled to form the merged token.
For VideoChat-Flash, we define a `bag' to be all the video tokens coming from the same clip. Thus, for this model, the number of bags are fixed but the size of each bag varies depending on the length of the input video. 

Note that both InternVideo2.5 and VideoChat-Flash use Hierarchical Compression (HiCo), where they reduce tokens in two stages - the first, as described above, and second, by performing multimodal token dropout during LLM inference~\cite{internvideo, videochatflash}.
Since token dropout is a form of learnable token reduction happening within the LLM, we think that the ability to preserve relevant tokens can be learnt during the finetuning phase of the LLM. 
Thus, we keep token dropping unchanged, and create token `bags' only from the first step of HiCo.

\subsection{CountLLM.}

For CountLLM, token merging happens inside the periodicity transformer. Specifically, the model learns a set of periodicity queries in its pretraining stage. Through the periodicity transformer, a cross-attention mechanism is applied between the raw video tokens (which act as keys) and these periodicity queries (which act as queries).
Subsequently, the transformer generates attention weights over the video tokens, and computes the output through a weighted average of the video tokens (values) with the attention weights. 
This cross attention framework results in a compressed number of output tokens, determined by the number of periodicity queries (which is generally much less compared to the number of raw video tokens).

The grouping of tokens into bags is more subtle in CountLLM compared to the models previously described, since each output token is a soft weighted average computed from \emph{all} the raw video tokens. This can also be seen as a `soft-merging' operation where all the raw video tokens are used to some extent, as determined by the periodicity transformer.
Treating the entire set of input video tokens as one bag is not ideal, since that will result in a single huge SSM being used to enhance every output token.
Instead, we group the input video tokens into bags by thresholding based on the attention weight. 
Specifically, we store the attention weights of the last layer in the periodicity transformer, which indicates how much each raw video token is being attended to for each query. Next, we apply a threshold $thresh$ on these attention weights, and put all video tokens exceeding this threshold into the same group.
Doing this process for every periodicity query yields different groups for each periodicity query. 
Finally, we merge the groups which have $\geq l$ number of common tokens, and this gives us the bags of tokens which are further used to compute the SSMs.
The idea is that a raw video token with a low enough attention weight does not contribute to the resulting output significantly. Thus, that input token is not considered part of the SSM.

We set the attention weight threshold $thresh = 0.05$ empirically, and merge the groups which have an intersection of $\geq l=5$ video tokens.

\section{Additional Implementation Details}

\subsection{Architecture and training}
The residual network R is a two-layer MLP, with a bottleneck dimension 512 and output dimension = 4096, the same as the token size of the LLM.
The gating network G is also an MLP with the same bottleneck dimension, with the output being a single scalar value $\alpha$, constrained to be between 0 and 1 by a sigmoid activation function.
We train both of these components with all the other layers of the model, but they have a separate learning rate. We run grid search for the learning rate for these models, with the optimal settings given in \cref{tab:hyperparams}.

\subsection{Variational Prompting.}
For training the models on counting queries, we create prompt templates to prevent model overfitting on a single type of question structure.
Specifically, for the \dataset~dataset, the annotations are in the form of (action, count) tuples. 
We convert them to natural language queries, like the ones shown in~\cref{lst:prompt-templates}. 
Each counting query is formatted into one of these hand-designed templates randomly to ensure diversity in the training set and to avoid model overfitting to a single prompt, which is essential to maintain the conversational ability of the model after training.

\lstset
{
    basicstyle=\scriptsize\ttfamily, 
    breaklines=true,                
    frame=lines,                    
    backgroundcolor=\color{gray!5}, 
    captionpos=b,                   
    showstringspaces=false,          
    label={lst:prompt-templates}
}

\begin{lstlisting}[language=Python, caption={List of prompt templates used for query-based repetition counting. <action> is a placeholder which is replaced by the relevant action according to the query, such as `pushups' or `jumping.' One of these templates is applied to every counting query at random to avoid prompt overfitting during training.}]

prompt_templates = [
    "How many repetitive <action> actions happen in the video?",
    "Count the number of repetitive <action> actions in the video.",
    "What is the total number of repetitive <action> actions in the video?",
    "Identify the quantity of repeated <action> actions shown.",
    "State the number of times <action> is performed here.",
    "Report the frequency of <action> repetitions in this clip.",
    "How often does <action> occur throughout the video?",
    "List the total repetitions of <action> visible in this footage."
]
\end{lstlisting}

\subsection{Parsing LLM outputs.}
Unlike the regression based models currently used for video counting, LLMs output natural language text tokens.
The responses from the models can be just a number, like 3, or a text sequence containing a number, like \texttt{twenty-five}. To extract the predicted number from such a response, we use a regular expression to check for digits in the response. If no digits are found, we detect keywords like `three', `twenty', `forty' etc. in the response. We also incorporate the functionality of detecting keywords like `hundred' or `thousand' in our script, which, along with the small unit-ten keywords, can parse any number written in English from 0 to 9,999. 
However, in practice, all the model responses are below 100, and we observe that this script is able to parse numbers from all of the model responses.  


\definecolor{codegreen}{rgb}{0,0.6,0}
\definecolor{codegray}{rgb}{0.5,0.5,0.5}
\definecolor{codepurple}{rgb}{0.58,0,0.82}
\definecolor{backcolor}{rgb}{0.96,0.96,0.96}

\lstset{
    language=Python,
    backgroundcolor=\color{backcolor},   
    commentstyle=\color{codegreen},
    keywordstyle=\color{magenta},
    numberstyle=\tiny\color{codegray},
    stringstyle=\color{codepurple},
    basicstyle=\scriptsize\ttfamily, 
    breakatwhitespace=false,         
    breaklines=true,                 
    captionpos=b,                    
    keepspaces=true,                 
    numbers=left,                    
    numbersep=5pt,                  
    showspaces=false,                
    showstringspaces=false,
    showtabs=false,                  
    tabsize=2,
    frame=single
}

\begin{lstlisting}[caption={Parsing function for number extraction from natural language responses from LLMs. The script is designed to handle a large range of numbers. In practice, this script is able to parse all the LLM outputs across all our experiments.}]
def extract_number_from_response(response_text):
    """
    Extracts a number from a string, making it more flexible.
    Handles digits (e.g., "56") and number words (e.g., "fifty").
    """
    if not isinstance(response_text, str):
        return None

    # 1. Look for digits first
    matches = re.findall(r'\d+', response_text)
    if len(matches) == 1:
        return int(matches[0])
    elif len(matches) > 1:
        return None

    # 2. Parse number words
    text = response_text.lower().replace('-', ' ') 
    words = re.findall(r'\b\w+\b', text)

    num_words = {
        'zero': 0, 'one': 1, 'two': 2, 'three': 3, 'four': 4, 
        'five': 5, 'six': 6, 'seven': 7, 'eight': 8, 'nine': 9,
        'ten': 10, 'eleven': 11, 'twelve': 12, 'thirteen': 13, 
        'fourteen': 14, 'fifteen': 15, 'sixteen': 16,
        'seventeen': 17, 'eighteen': 18, 'nineteen': 19, 
        'twenty': 20, 'thirty': 30, 'forty': 40, 'fifty': 50,
        'sixty': 60, 'seventy': 70, 'eighty': 80, 'ninety': 90
    }
    magnitude_words = {'hundred': 100, 'thousand': 1000, 'million': 1000000}
    
    sequence_to_parse = []
    for word in words:
        if word in num_words or word in magnitude_words:
            sequence_to_parse.append(word)
        elif sequence_to_parse:
            break
            
    if not sequence_to_parse:
        return None

    total = 0
    current_group_val = 0
    for word in sequence_to_parse:
        if word in num_words:
            current_group_val += num_words[word]
        elif word in magnitude_words:
            multiplier = magnitude_words[word]
            current_group_val = current_group_val if current_group_val > 0 else 1
            total += current_group_val * multiplier
            current_group_val = 0

    total += current_group_val
    
    if total > 0 or "zero" in sequence_to_parse:
        return total
    else:
        return None
\end{lstlisting}

\subsection{Changes made to CountLLM.}
\label{sec:supple-countllm-changes}


CountLLM~\cite{countllm} is a vision language model specially designed for the repetitive action counting (RAC) task. 
Since the training code or model weights are not publicly available for the CountLLM model, we have to re-implement the model. 
As a sanity check, we reproduce the model's results on the RepCount dataset - we achieve an MAE of 0.165 compared to the reported 0.162 in \cite{countllm}, showing that our re-implementation is sound.
However, to use it for the query-based counting task on long videos, we make some changes to the model as described below.

CountLLM was primarily designed to count the number of repetitions in short videos which contain a single action. As such, the prompt design in CountLLM also contains a general description of what a repetitive activity is.
However, we focus on the query-based counting task in this work. This means that the input video contains lots of actions, and the model must count only the repetitions of the action specified in the query. 
CountLLM does not support this by default. As such, we have to modify the prompt given to the model, to include the desired action which is supposed to be counted. 
Since CountLLM has been designed for short RAC videos, it samples a fixed $n=32$ frames from the video. To better enable it to handle the longer videos in \dataset, we change this to $n=128$, consistent with the other models we use.
Similarly, the original CountLLM used 64 learnable periodicity queries. Similar to $n$, we scale this by a factor of four to 256 periodicity queries. 
Further, since the model is not trained on query-based counting tasks, we train the model on \dataset.

Apart from making the above changes to adapt the method to the query based counting task for longer videos, we also upgrade the model's LLM decoder to the more recent InternLM2-7B~\cite{internlm2} instead of the older Vicuna-7B~\cite{vicuna2023}. 
Similarly, we also upgrade the vision encoder to InternViT-300M-448px~\cite{internvit}, rather than the Swin Transformer used in the original work~\cite{countllm}.

Apart from these, we keep all remaining settings similar to the ones described in the paper. 
We train all parameters of the linear projector and the periodicity transformer, and apply LoRA to the Video encoder and the LLM, using a rank $r=16$. The LLM's output format is standardized to a numeric format $[abcd,e,f]$ (E.g. $[0021, 0, 1]$) where abcd is a four-digit integer and e and f and start and end flags respectively~\cite{countllm}.
We set the number of layers in the periodicity transformer to 12.
Semantic-Aware alignment and Periodicity aware-alignment pretraining, using a CLIP text encoder~\cite{clip} is performed for the periodicity queries and periodicity transformer before the final instruction tuning on \dataset.


\begin{table*}[ht]
\centering
\caption{
\label{tab:hyperparams}
The different hyperparameters we used to train \approach~with different Video-LLM backbones.
IV2.5 refers to InternVideo2.5, and VC-F refers to VideoChat-Flash. 
Unless otherwise specified, the settings are the same as the original implementations~\cite{internvideo, videochatflash}. For CountLLM~\cite{countllm}, we have tried to follow the settings mentioned in the paper, with changes specified in \cref{sec:supple-countllm-changes}.
}
\small
\begin{tabular}{@{}lccc@{}}
\toprule
\textbf{Hyperparameter} & \textbf{IV2.5} & \textbf{VC-F} & \textbf{CountLLM} \\ \midrule
Fine-tuning Method & Full fine-tuning & Full fine-tuning & LoRA \\
Batch Size & 16 & 8 & 16 \\
Learning Rate (LLM) & $1 \times 10^{-5}$ & $1 \times 10^{-5}$ & $1 \times 10^{-5}$ \\
Learning Rate (ViT) & $2 \times 10^{-6}$ & $2 \times 10^{-6}$ & $2 \times 10^{-6}$ \\
Learning Rate (Connector) & $1 \times 10^{-5}$ & $1 \times 10^{-5}$ & $1 \times 10^{-5}$ \\
Learning Rate ($R$ \& $G$) & $1 \times 10^{-4}$ & $5 \times 10^{-4}$ & $1 \times 10^{-4}$ \\
Weight Decay & 0 & 0 & 0 \\
Warmup Ratio & 0.03 & 0.03 & 0.03 \\
LR Scheduler & Cosine & Cosine & Cosine \\
Number of Frames & 128 & 128 & 128 \\
Precision & BF16 & BF16 & BF16 \\
Number of Epochs & 1.0 & 1.0 & 1.0 \\
Video Start/End Tokens & No & No & No \\ \midrule
\textit{Model-Specific settings} & & & \\
mm\_patch\_merge\_type & - & spatial\_nopad & - \\
image\_aspect\_ratio & - & anyres\_nopad & - \\
LoRA Target Modules & - & - & $W_q, W_k, W_v$ \\
LoRA Rank ($r$) & - & - & 16 \\
Num Periodicity Queries & - & - & 256 \\
Periodicity Transformer Depth & - & - & 12 \\ \bottomrule
\end{tabular}

\end{table*}

\subsection{Hyperparameter search for static residual weight}
In \cref{sec:ablations} of the main paper, we try a static residual variant of \approach~where there is no $G$ network to dynamically predict the query weight $\alpha$. Instead, $\alpha$ is treated as a fixed hyperparameter here.
We try three values of $\alpha \in \{0.01, 0.05, 0.1\}$ and train separate models with these different hyperparameters. We observe that $\alpha = 0.05$ gives the best performance, which is the result reported in \cref{tab:enhancement-ablation} of the main paper.

\section{Failure cases}
\begin{figure*}[t]
    \centering
    \includegraphics[width=\linewidth]{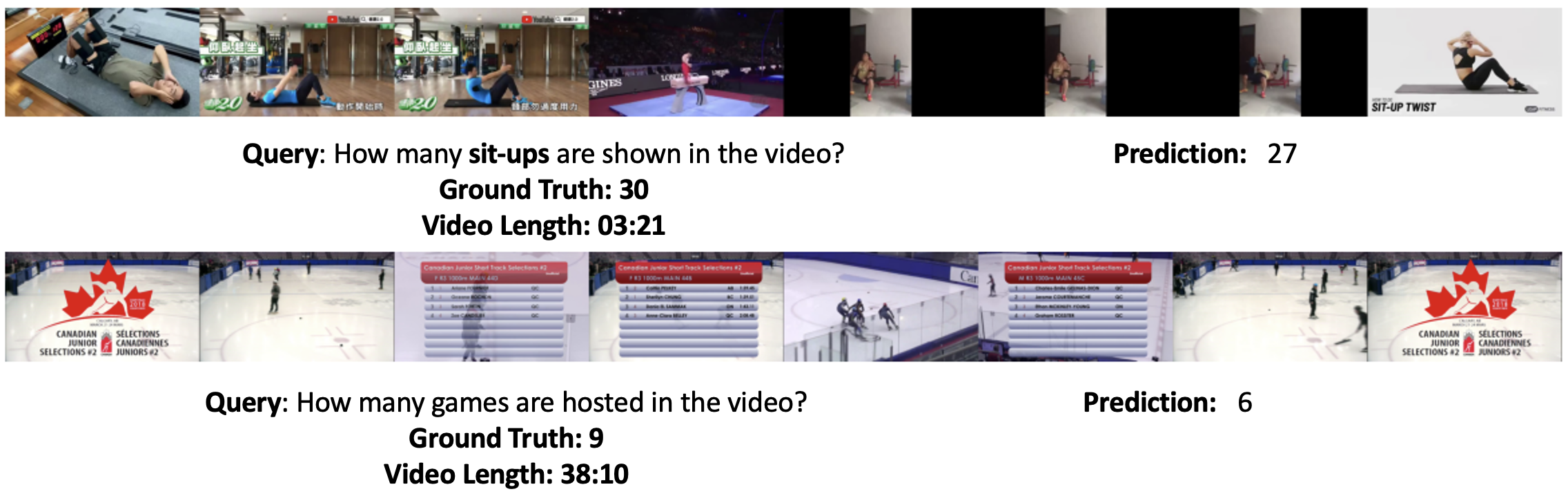}
    \caption{Some example failure cases of \approach~with InternVideo2.5. We can see that the model may fail in the high-count range, or if the video is too long.}
    \label{fig:failure-cases}
\end{figure*}

Here, we show some example failure cases of the model. Specifically, we analyze some examples using the \approach-enhanced InternVideo2.5 model. 
We observe that the model can fail in situations where the video length is very large, or when the actions are being repeated a large number of times.
Understanding of the whole video is required to accomplish a fine-grained counting task, and this can become very difficult if the length of the video increases. 
Also, if the actions happen very close to each other, the model may miss some repetitions due to the way video frames are sampled - thus it is also likely to fail in higher count scenarios. We have shown some examples of these cases in \cref{fig:failure-cases}.

\section{LoRA and Mixed-data Finetuning}
\label{sec:lora-mixed}

\subsection{LoRA finetuning baselines}
Throughout our experiments, we follow the finetuning method of the original backbone while training \approach, to remain consistent with each backbone's implementation. As detailed in \cref{tab:hyperparams}, this means LoRA for CountLLM and full finetuning for InternVideo2.5 and VideoChat-Flash. Thus, the CountLLM rows in \cref{tab:main}---both the vanilla finetuned and the \approach~versions---constitute LoRA experiments.

In addition, we also finetune InternVideo2.5 with LoRA as a further baseline for comparison against \approach. This LoRA-finetuned baseline achieves an MAE of 0.82 on \dataset, compared to 0.51 MAE for the fully finetuned baseline, but retains general performance slightly better, achieving 61.1\% on Video-MME compared to 60.7\% for full finetuning.
Thus, LoRA finetuning is slightly better at preserving general video understanding, but performs considerably worse on the target counting task. \approach~outperforms both the LoRA and the fully finetuned baselines.

\subsection{Mixed-data finetuning}
We chose not to finetune using a mix of counting and general video data, since we consider it less practical: requiring general video data alongside counting data to preserve general performance is a less desirable setting than what we target in this work.
Notably, \approach~already retains general video understanding performance while being finetuned only on counting data, without requiring any mixed-data finetuning.

\section{Additional experiments}


\subsection{Evaluation on RepCount}

\begin{table}
\centering
\resizebox{0.9\linewidth}{!}{%
\begin{tabular}{c|cc}
\textbf{Method}                                       & \textbf{MAE (↓)}                                   & \textbf{OBO accuracy (↑)}                           \\ 
\hline
\textcolor[rgb]{0.502,0.502,0.502}{Context~\cite{ucfrep}}           & \textcolor[rgb]{0.502,0.502,0.502}{0.879}          & \textcolor[rgb]{0.502,0.502,0.502}{0.155}           \\
\textcolor[rgb]{0.502,0.502,0.502}{Sight and Sound~\cite{siandso}}   & \textcolor[rgb]{0.502,0.502,0.502}{0.732}          & \textcolor[rgb]{0.502,0.502,0.502}{0.196}           \\
\textcolor[rgb]{0.502,0.502,0.502}{TransRAC~\cite{transrac}}          & \textcolor[rgb]{0.502,0.502,0.502}{0.443}          & \textcolor[rgb]{0.502,0.502,0.502}{0.291}           \\
\textcolor[rgb]{0.502,0.502,0.502}{Full~\cite{li2023full_counting}}              & \textcolor[rgb]{0.502,0.502,0.502}{0.41}           & \textcolor[rgb]{0.502,0.502,0.502}{0.327}           \\
\textcolor[rgb]{0.502,0.502,0.502}{MFL~\cite{mfl}}               & \textcolor[rgb]{0.502,0.502,0.502}{0.384}          & \textcolor[rgb]{0.502,0.502,0.502}{0.386}           \\
\textcolor[rgb]{0.502,0.502,0.502}{RepNet~\cite{repnet}}            & \textcolor[rgb]{0.502,0.502,0.502}{0.33}           & \textcolor[rgb]{0.502,0.502,0.502}{0.53}            \\
\textcolor[rgb]{0.502,0.502,0.502}{ESCounts~\cite{ESCounts}}          & \textcolor[rgb]{0.502,0.502,0.502}{0.213}          & \textcolor[rgb]{0.502,0.502,0.502}{0.563}           \\
\textbf{\textcolor[rgb]{0.502,0.502,0.502}{CountLLM~\cite{countllm}}} & \textbf{\textcolor[rgb]{0.502,0.502,0.502}{0.162}} & \textbf{\textcolor[rgb]{0.502,0.502,0.502}{0.639}}  \\ 
\hline
InternVideo2.5                                        & 1.03                                               & 0.19                                                \\
Vanilla finetuning                                    & 0.51                                               & 0.26                                                \\
\textbf{\approach~(ours)}                         & \textbf{0.42}                                      & \textbf{0.4}                                       
\end{tabular}
}
\caption{
\label{tab:repcount-eval}
Evaluation of RAC methods on the RepCount~\cite{transrac} dataset. 
We use the InternVideo2.5 model when reporting our results. 
All of the models in the upper part of the table, shown in gray, are trained on the original RepCount videos specifically for the single-action counting task. 
On the contrary, the models in the lower part of the table are more general-purpose models which can be used for the query-based counting and other tasks on complex videos with multiple actions.
}
\end{table}

In this section, we evaluate our models on the traditional RAC dataset RepCount~\cite{transrac}. The results are shown in \cref{tab:repcount-eval}. 
While other models have been trained specifically on RAC datasets, and they can perform well on counting in single-action videos, our models are more generalized and have been trained on the query-based counting task. 
However, we observe that ETCounts can still improve performance over the base InternVideo2.5 model even for single action counting.

\subsection{Zero-shot evaluation on OVR}
\label{sec:ovr-eval}
We also evaluate our model directly on the RAC dataset OVR~\cite{ovr}.
\approach~achieves an MAE of 0.45 on OVR, compared to the SOTA OVRCounter's 0.39~\cite{ovr}.
Note that our model has not been trained on OVR videos, and OVR is also a specialized RAC dataset containing few second long video clips.
OVRCounter can be conditioned on text as well, but it has only been evaluated on the single-action dataset OVR.
Due to lack of publicly available code, we are not able to evaluate its reasoning abilities on multi-action videos from \dataset.

\subsection{Detailed evaluation on MVBench}

\begin{table*}
\centering
\resizebox{0.5\linewidth}{!}{%
\begin{tabular}{c|cc}
\textbf{Task Type}        & \textbf{\approach} & \textbf{InternVideo2.5}  \\ 
\hline
egocentric\_navigation    & 38.00                 & 39.00                    \\
object\_shuffle           & 41.75                 & 40.72                    \\
action\_localization      & 47.34                 & 44.68                    \\
fine\_grained\_action     & 46.00                 & 45.00                    \\
action\_count             & 66.84                 & 65.82                    \\
state\_change             & 69.70                 & 69.70                    \\
moving\_direction         & 73.71                 & 74.23                    \\
character\_order          & 75.52                 & 75.52                    \\
action\_prediction        & 73.66                 & 75.81                    \\
unexpected\_action        & 76.00                 & 77.50                    \\
counterfactual\_inference & 84.97                 & 84.97                    \\
object\_interaction       & 82.26                 & 85.48                    \\
action\_sequence          & 85.79                 & 85.79                    \\
moving\_count             & 86.36                 & 85.86                    \\
scene\_transition         & 93.00                 & 92.00                    \\
action\_antonym           & 91.50                 & 92.00                    \\
object\_existence         & 93.97                 & 94.47                    \\
moving\_attribute         & 95.92                 & 96.43                    \\ 
\hline
\textbf{Overall}          & \textbf{73.39}        & \textbf{73.65}          
\end{tabular}
}
\caption{
\label{tab:perf-retention-mvbench-iv}
Task-wise performance analysis on MVBench~\cite{mvbench} benchmark, using the InternVideo2.5 model with \approach. Our method is still able to retain performance across different tasks on this new benchmark even after counting specific training.
Note that similar to the full Video-MME evaluation, all the queries in MVBench are multiple-choice questions. This includes the counting queries. 
}

\end{table*}

Like Video-MME, MVBench also contains different video understanding tasks.
Apart from the general performance reported in the main paper, we perform task-wise evaluation of \approach~using the InternVideo2.5 backbone on this benchmark.
We include these results in \cref{tab:perf-retention-mvbench-iv}.
Similar to the trend observed in Video-MME, we can see that the \approach~ model can retain most of the performance of the original model, even after counting-specific retraining. 
This further demonstrates the robustness and performance retention capabilities of our SSM framework.

\subsection{Comparison with closed-source models}
Closed source models like GPT-4o (55\%) and Gemini 1.5 Pro (60\%) lead on Video-MME counting~\cite{videomme} over ETCounts (45.28\% with VideoChat-Flash, from \cref{tab:task-wise-videomme}). 
Note that these closed-source models are trained on massive, private datasets. Further, these models likely utilize $\sim$200B parameters compared to our 7B model.

\subsection{Size of each bag $b$.}
\begin{figure}[t]
    \centering
    \includegraphics[width=\linewidth]{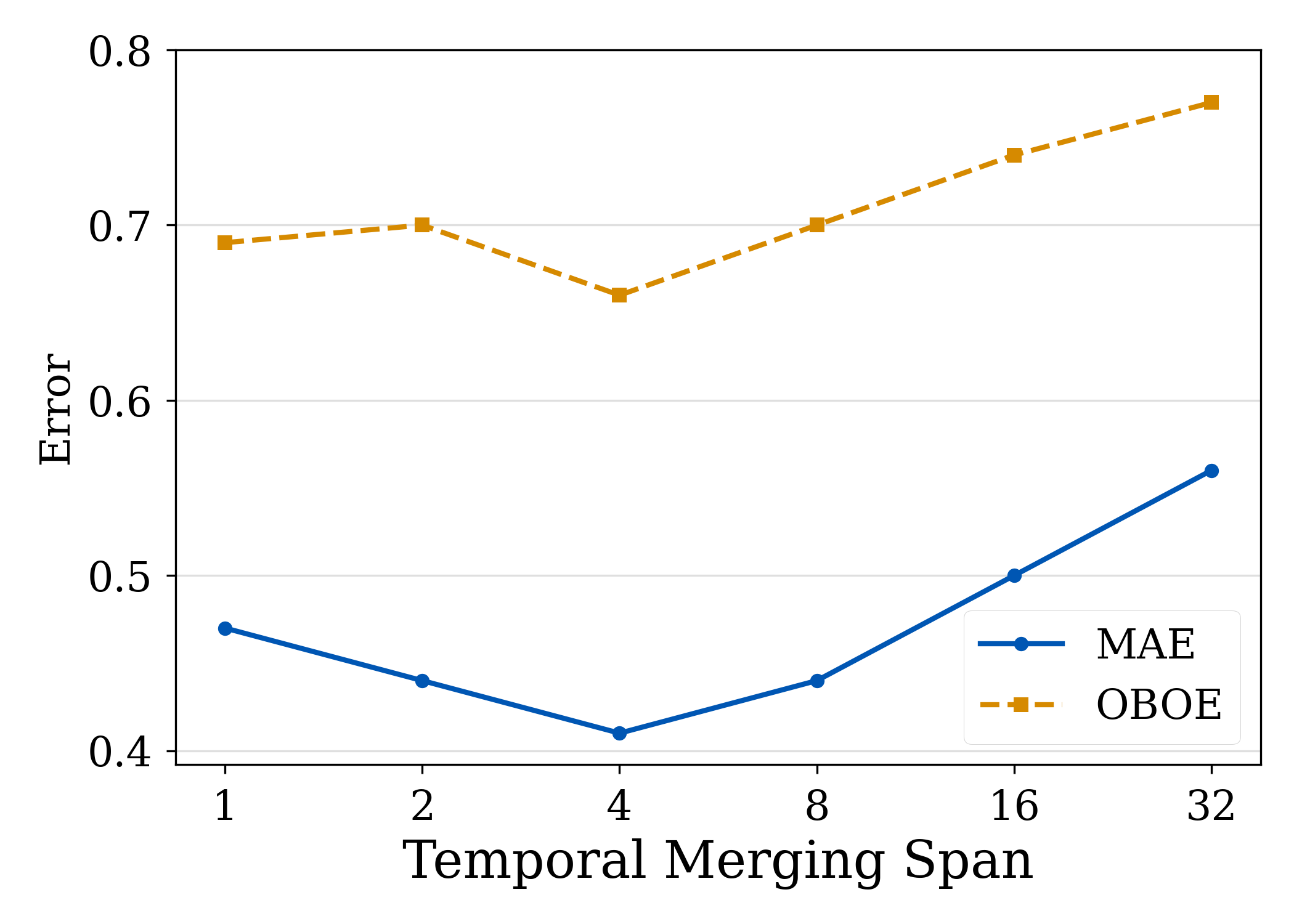}
    \caption{Effect of temporal merging span. A higher temporal span means fewer but larger SSMs, and vice versa. We observe that 4 frames provides the optimal balance for \approach~on InternVideo2.5.}
    \label{fig:temporal-span}
    \vspace{-3mm} 
\end{figure}

Recall from \cref{sec:ssm-computation} that token merging is done after grouping visual tokens into bags. 
For InternVideo2.5, each of these bags consists of tokens from frames within a fixed `temporal span'. 
For example, a temporal span of 4 means that tokens from 4 frames are `bagged' together. 
For the InternVideo2.5 model, this temporal span can be changed during inference time.
This effectively lets us control the size of each bag, and thus the number of SSMs. A higher temporal span increases $T$ and reduces $B$ - yielding larger (but fewer) bags of tokens, yielding larger (but fewer) SSMs.
From \cref{fig:temporal-span}, we can see that the right balance is achieved by a temporal span of 4 frames.
Note that while \approach~can be used with any model, this analysis is model-specific to InternVideo2.5, because it groups tokens in a way which allows a flexible bag size.
A model like CountLLM, for instance, which trains the periodicity transformer to output a fixed number of periodicity queries, does not allow such flexibility.
However, this model-specific analysis is still insightful as it points towards the existence of an optimal ratio between the number and size of SSMs.



\begin{figure}[t]
    \centering
    \includegraphics[width=\linewidth]{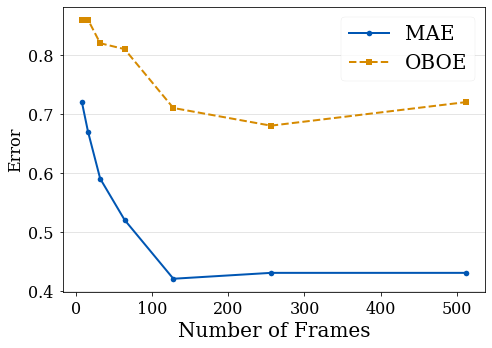}
    \caption{Effect of number of frames sampled on \dataset~using InternVideo2.5 with \approach. Error plateaus after 128 frames.}
    \label{fig:num-frames}
    \vspace{-3mm}
\end{figure}

\subsection{Effect of number of frames.}
Recall that we sample a fixed $n$ frames from every video. 
Here, we analyse model performance by varying $n$.
The results are shown in \cref{fig:num-frames}. 
We observe that too few frames are very limiting, and keep observing diminishing returns on increasing $n$.
Interestingly, performance even drops slightly after a threshold. 
Higher $n$ means more tokens, which increases the number of bags in InternVideo2.5. 
This reduces the time frame each bag corresponds to, essentially decreasing the `field of view' of a bag (and thus, the SSM). We think this might be causing this increase in error after $n=128$.

\subsection{Varying the number of sampled frames}
\begin{figure}
    \centering
    \includegraphics[width=0.8\linewidth]{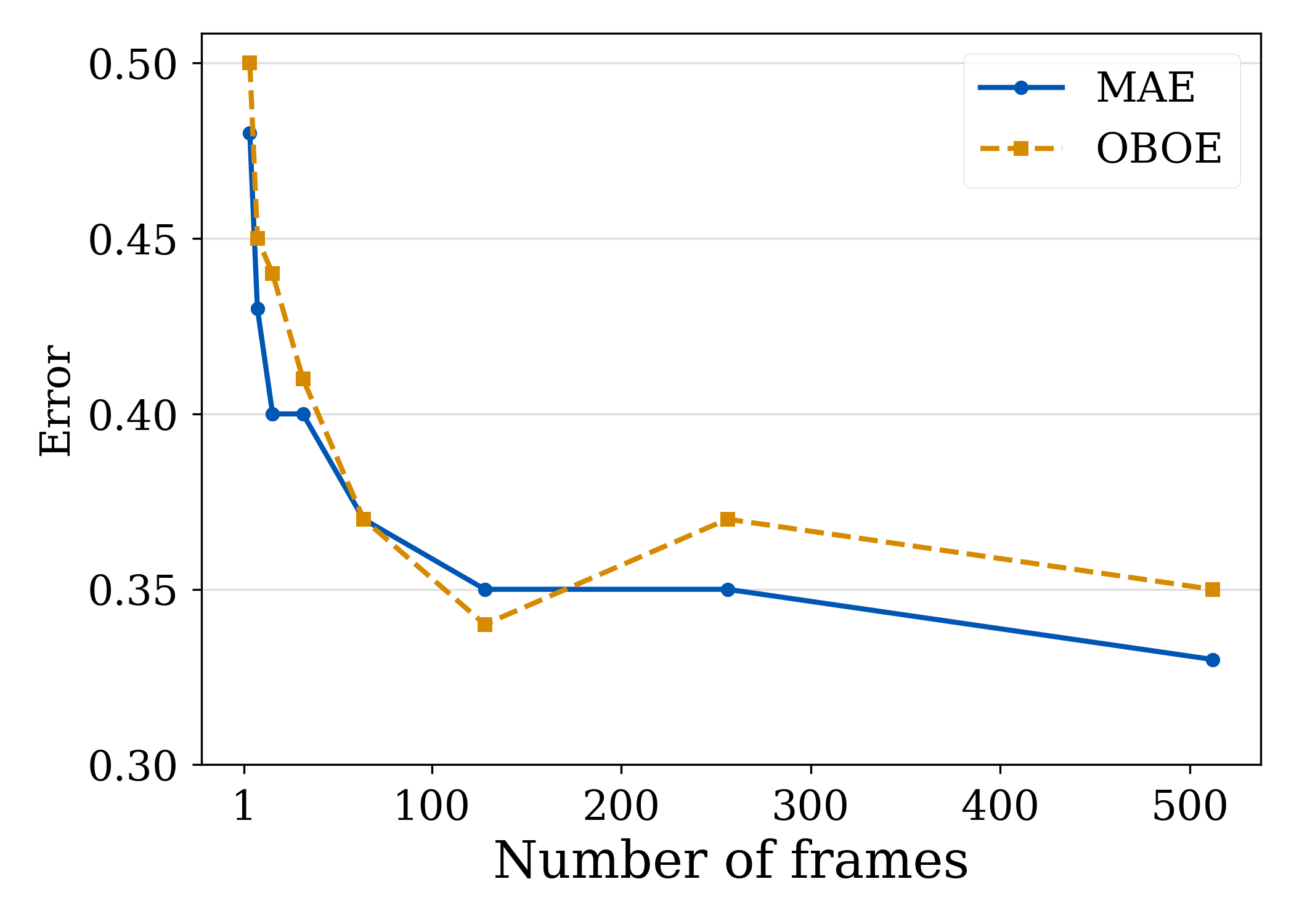}
    \caption{Counting error on the Video-MME counting subset by varying the number of sampled frames, for the InternVideo2.5 model with \approach.
    }
    \label{fig:num_frames_videomme}
\end{figure}

In the main paper, we have performed error analysis by varying the number of frames sampled on \dataset. In \cref{fig:num_frames_videomme}, we perform the same analysis for the counting subset of Video-MME. 
We observe a similar trend here; the counting error plateaus (or has only a minor reduction) after 128 frames.

The fact that we get diminishing returns at the same number of frames for both Video-MME and \dataset~is interesting, considering the differences in the video lengths for these two benchmarks.
\dataset~contains 3-4 minute long videos, and Video-MME contains videos between 2 minutes - 1 hour; as such, we would have expected the error to continue to reduce as we sample more frames in Video-MME. 
Perhaps the number of videos which are long enough to benefit from more than 128 frames is low compared to the shorter videos, so the overall metric does not change much as we sample frames. 
We verify this, and indeed, out of the total counting queries, only 18\% belong to `long' videos in Video-MME. This indicates that the skewed distribution of the counting queries toward shorter videos may be one reason for this plateau in performance. 

\subsection{Isolating the contribution of self-similarity}
\label{sec:controls}
The fusion ablation in \cref{tab:enhancement-ablation} of the main paper compares different ways of injecting SSM features (Concat, FiLM, Static Residual, Dynamic Residual), but all of these variants use the real SSM features. 
To directly test whether our gains stem from the self-similarity content itself, rather than from the added parameter capacity of the residual network $R$ and gating network $G$, or from the residual/gating mechanism alone, we run additional control experiments with InternVideo2.5 on \dataset. 
These experiments keep the architecture and parameter count of $R$ and $G$ identical to our full method---an addition of approximately 2M parameters, or $\sim$0.03\% of the 7B-parameter backbone.

\textbf{Random SSM features.} We replace the SSM features fed into $R$ with random values sampled from the same distribution as the real SSM features, leaving the network architecture and parameter count unchanged. This isolates whether the gain comes from added network capacity rather than from the self-similarity content itself.

\textbf{Random query embedding.} We replace the query embedding fed into $G$ with a random vector from the same distribution as the query embedding. In this experiment, we keep the SSM features passed through $R$, and the parameters and architecture of $G$ itself, identical to our full method.
Since $G$'s output $\alpha$ no longer depends on any meaningful query information, this effectively yields a random gating factor, even though $G$'s parameters are still present and applied. 
This isolates whether query-conditioned gating, independent of the SSM content, is responsible for the gain.

Results are shown in \cref{tab:control-ablation}. Using random, non-SSM features (0.53 MAE) performs even worse than Vanilla Finetuning (0.51 MAE), despite having exactly the same additional parameter count as our full method---confirming that added capacity alone does not explain our gains, and can in fact hurt performance by adding noise for the model to contend with. 
Using a random query embedding (0.46 MAE, with real SSM features passed through $R$) performs close to the Static Residual baseline (0.45 MAE), but considerably worse than our method with a query-conditioned gating factor (0.41 MAE)---confirming that gains are not attributable to the parameters introduced by the gating mechanism alone.
Together, these controls show that both the self-similarity content captured by the SSM and the query-conditioned gating mechanism are necessary to achieve our best performance.

\begin{table}[t]
\centering
    \begin{tabular}{c|c} 
        \textbf{Method} & \textbf{MAE} \\
        \hline
        Random SSM features & 0.53 \\
        Vanilla Finetuning              & 0.51 \\
        Random query embedding           & 0.46 \\
        Static Residual                 & 0.45 \\
        \textbf{Dynamic Residual (\approach)} & \textbf{0.41}
    \end{tabular}
    \vspace{-2mm}
    \caption{Control experiments isolating the contribution of self-similarity content from added capacity and gating, using InternVideo2.5 on \dataset.}
    \vspace{-5mm}
\label{tab:control-ablation}
\end{table}

\subsection{Extra compute cost}
\label{sec:compute}
For additional processing of the SSM and the query in \approach, we introduce two additional networks: 1) the residual network $R$ and 2) the gating network $G$. 
These two networks combined add approximately 0.002B additional parameters, an increase of $\sim0.03\%$ for the 7B Video-LLMs we use. 
This leads to an increase in peak GPU memory usage by 64MB in FP16. This is insignificant compared to the 22GB memory used by the 7B Video-LLMs during inference.
As such, the increase in the compute cost is minimal as \approach~only introduces two lightweight networks in the Video-LLM pipeline.

\textbf{SSM computation is not quadratic in the number of frames.} Computing an SSM for a bag of size $T$ involves a $T \times T$ self-similarity matrix, and so has a cost quadratic in $T$. However, this does not translate to a cost quadratic in the number of input frames or tokens. The bag size $T$ is fixed (e.g., determined by the temporal span for InternVideo2.5, see \cref{sec:backbone-specific-details}), independent of the total video length. Increasing the number of frames only increases the number of bags $B$, not the size $T$ of each bag. Since the cost of computing all SSMs scales as $B \times O(T^2)$ with $T$ fixed, the total SSM computation cost scales linearly, not quadratically, with the number of frames or tokens.


\end{document}